%% file: main.tex
\documentclass[conference]{IEEEtran}

\input{preamble}

\begin{document}

\title{\methodAbbr{}: \paperSubtitle{}}

\author{\authorblockN{Shahram Najam Syed\textsuperscript{1},
Arthur Jakobsson\textsuperscript{1},
Chien Erh Lin\textsuperscript{2},
Prayuj Sachdev\textsuperscript{3} and
Jeffrey Ichnowski\textsuperscript{1}}
\authorblockA{\textsuperscript{1}Robotics Institute, Carnegie Mellon University}
\authorblockA{\textsuperscript{2}Amazon Robotics}
\authorblockA{\textsuperscript{3}Department of Electrical and Computer Engineering, Carnegie Mellon University}
\authorblockA{\texttt{\{snsyed, ajakobss, prayujs, jichnows\}@andrew.cmu.edu, chienerh@amazon.com}}}

\makeatletter
\let\thingmaketitle\@maketitle
\renewcommand{\@maketitle}{\thingmaketitle\input{figures/hero}}
\makeatother

\maketitle
\setcounter{figure}{1}

\begin{abstract}
\input{sections/abstract}
\end{abstract}

\IEEEpeerreviewmaketitle

\input{sections/section-1-introduction}
\input{sections/section-2-related-work}
\input{sections/section-3-problem}
\input{figures/architecture}
\input{sections/section-4-method}
\input{sections/section-5-experiments}
\input{sections/section-6-conclusion}
\input{sections/section-7-limitations}


\clearpage
\bibliographystyle{plainnat}
\bibliography{references}


\end{document}

%% file: preamble.tex
\usepackage{times}
\usepackage[numbers]{natbib}
\usepackage{multicol}

\usepackage{amssymb}
\usepackage{amsmath}
\usepackage{graphicx}
\usepackage[dvipsnames]{xcolor}
\usepackage{tikz}
\usetikzlibrary{arrows.meta,positioning,calc,backgrounds,fit}
\usepackage{booktabs}
\usepackage{multirow}
\usepackage{tabularx}
\usepackage{algorithm}
\usepackage{algpseudocode}
\usepackage[separate-uncertainty=true]{siunitx}
\usepackage[bookmarks=true]{hyperref}

\newcommand{\paperSubtitle}{Driving Frozen Vision-Based Robot Policies by Active Touch}
\newcommand{\methodAbbr}{THING}



%% file: figures/hero.tex
\noindent\begin{minipage}{\textwidth}
    \centering
    \makeatletter\def\@captype{figure}\makeatother
    \begin{tikzpicture}[
        x=1cm, y=1cm,
        img/.style={inner sep=0pt, outer sep=0pt},
        lbl/.style={font=\scriptsize, align=center, inner sep=1pt},
        head/.style={font=\footnotesize\bfseries, inner sep=1pt},
        blk/.style={draw, rounded corners=3pt, line width=0.9pt, minimum width=0.6cm, minimum height=4.4cm, inner sep=0pt},
        flow/.style={-{Latex[length=4pt]}, line width=0.7pt},
        loop/.style={-{Latex[length=4pt]}, line width=0.8pt, draw=orange!85!black, rounded corners=3pt},
        link/.style={draw=teal!60!gray, line width=0.7pt},
        frame/.style={draw=teal!60!gray, line width=0.8pt, rounded corners=1pt},
    ]
        \node[img, anchor=south west] (scene) at (0,2.5) {\includegraphics[width=2.8cm]{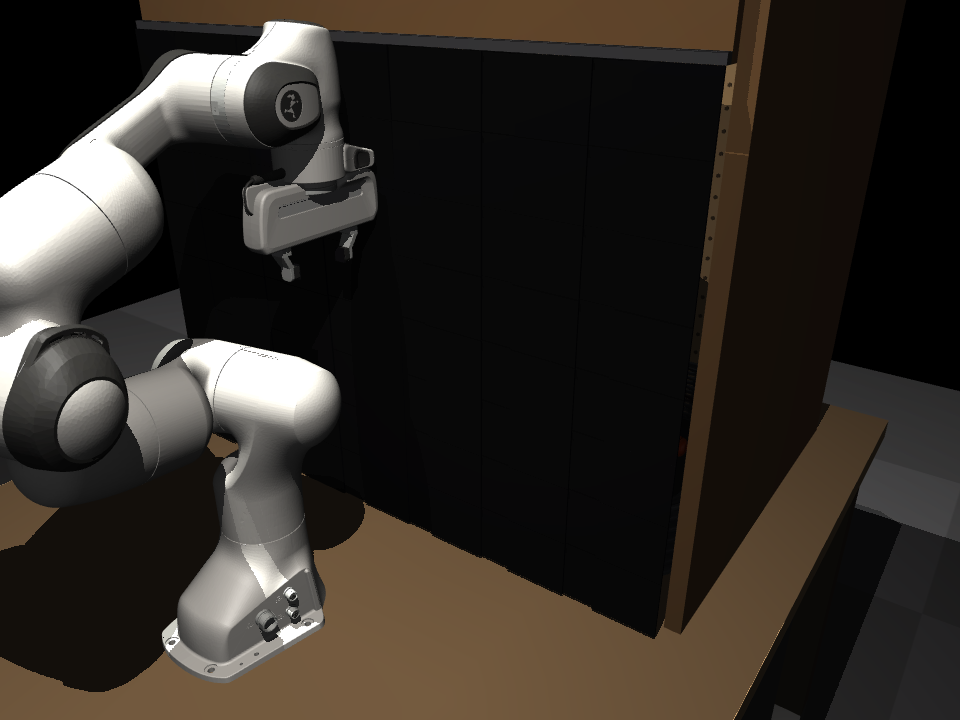}};
        \node[img, anchor=south west] (hidden) at (0,0.75) {\includegraphics[width=2.8cm]{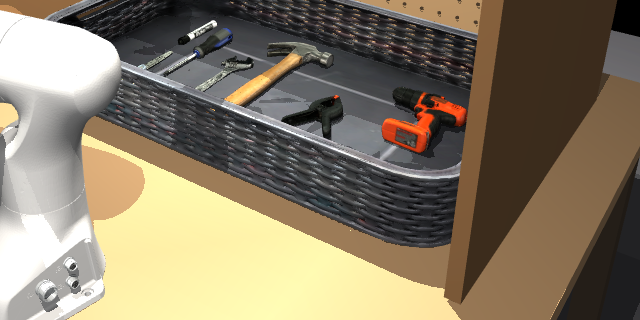}};
        \draw[frame] (hidden.south west) rectangle (hidden.north east);
        \draw[frame] (1.30,2.85) rectangle (2.39,4.47);
        \draw[link] (hidden.north west) -- (1.30,2.85);
        \draw[link] (hidden.north east) -- (2.39,2.85);
        \node[lbl] at (1.4,0.4) {Hidden objects, never\\observed by the camera};
        \node[head] at (1.4,4.9) {Vision-Denied Scene};
        \draw[line width=0.7pt] (0,4.7) -- (2.8,4.7);

        \node[head] at (5.52,4.9) {Contact Observation $o_t$};
        \draw[line width=0.7pt] (3.6,4.7) -- (7.45,4.7);
        \foreach \r/\y/\t in {1/3.975/1, 2/2.525/2, 3/0.875/T} {
            \node[lbl, font=\footnotesize] at (3.2,\y) {$t{=}\t$};
            \node[img] (gl\r) at (3.98,\y) {\includegraphics[width=0.74cm]{figures/images/hero/gelL\r.png}};
            \node[img] (gr\r) at (4.78,\y) {\includegraphics[width=0.74cm]{figures/images/hero/gelR\r.png}};
            \node[img] (gt\r) at (5.58,\y) {\includegraphics[width=0.74cm]{figures/images/hero/gelT\r.png}};
            \node[img] (hp\r) at (6.7,\y) {\includegraphics[height=1.2cm]{figures/images/hero/hand\r.png}};
            \draw[gray!60, line width=0.4pt, rounded corners=2pt] (3.55,\y-0.62) rectangle (7.45,\y+0.62);
            \draw[flow] (7.45,\y) -- (7.65,\y);
            \draw[flow] (8.25,\y) -- (8.5,\y);
            \draw[flow] (9.1,\y) -- (9.35,\y);
            \node[img] (b\r) at (10.425,\y) {\includegraphics[width=2.15cm]{figures/images/hero/belief\r.png}};
            \draw[flow] (11.5,\y) -- (11.75,\y);
            \draw[flow] (12.65,\y) -- (12.9,\y);
            \node[img] (z\r) at (13.8,\y) {\includegraphics[width=1.8cm]{figures/images/hero/tok\r.png}};
        }
        \node[font=\footnotesize] at (3.2,1.74) {$\vdots$};
        \node[font=\footnotesize] at (5.5,1.74) {$\vdots$};
        \node[font=\footnotesize] at (10.425,1.74) {$\vdots$};
        \node[font=\footnotesize] at (13.8,1.74) {$\vdots$};
        \node[lbl] at (4.5,0.06) {tactile $\mathbf{T}_t$};
        \node[lbl] at (6.5,0.06) {pose $p_t$, wrench $w_t$};

        \node[blk, fill=gray!14, draw=gray!70!black] (enc) at (7.95,2.4) {\rotatebox{90}{\footnotesize\bfseries\color{gray!70!black} Tactile Encoder}};
        \node[blk, fill=violet!14, draw=violet!70!black] (wm) at (8.8,2.4) {\rotatebox{90}{\footnotesize\bfseries\color{violet!70!black} Tactile World Model}};
        \node[blk, minimum width=0.9cm, fill=teal!14, draw=teal!60!black] (rend) at (12.2,2.4) {\rotatebox{90}{\footnotesize\bfseries\color{teal!60!black}\shortstack{Touch-to-Token\\Renderer}}};
        \node[blk, fill=blue!10, draw=blue!60!black] (pol) at (15.25,2.4) {\rotatebox{90}{\footnotesize\bfseries\color{blue!60!black} Frozen Policy}};

        \node[head] at (10.425,4.9) {Belief $b_t$};
        \draw[line width=0.7pt] (9.35,4.7) -- (11.5,4.7);
        \node[head] at (13.8,4.9) {Rendered Tokens};
        \draw[line width=0.7pt] (12.9,4.7) -- (14.7,4.7);

        \node[lbl] (g) at (12.0,5.3) {Instruction $g$, ``pick up the drill''};
        \draw[flow, rounded corners=3pt] (g.west) -- (8.95,5.3) -- (8.95,4.6);
        \node[lbl] (mu) at (5.52,5.3) {Object locations $\mu_j$, unlabeled};
        \draw[flow, rounded corners=3pt] (mu.east) -- (8.65,5.3) -- (8.65,4.6);
        \draw[flow, rounded corners=3pt] (g.east) -- (15.25,5.3) -- (pol.north);

        \node[img, anchor=north] (zd) at (12.2,-0.08) {\includegraphics[width=1.15cm]{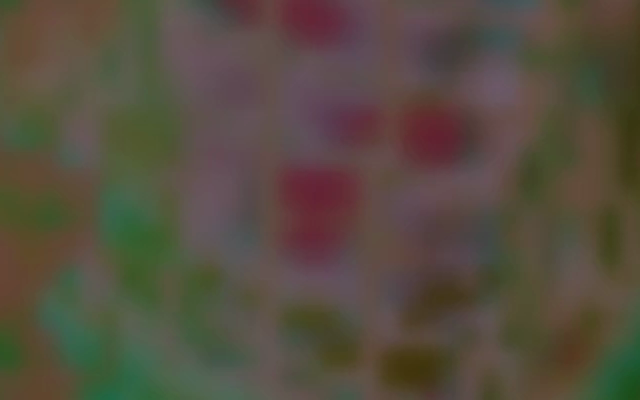}};
        \draw[flow] (zd.north) -- (rend.south);
        \node[lbl, anchor=west, align=left] at (12.9,-0.44) {Vision-denied tokens\\$Z^{\circ} = E_v(I^{\circ})$};

        \draw[flow] (14.7,0.875) -- (14.95,0.875);

        \draw[loop] (8.65,0.2) -- (8.65,-0.6) -- (-0.2,-0.6) -- (-0.2,3.91) -- (0.02,3.91);
        \node[lbl, text=orange!85!black] at (4.2,-0.4) {next contact $c_{t+1}$, selected by expected information gain};

        \foreach \i/\y in {1/3.85, 2/2.4, 3/0.95} {
            \node[img, anchor=west] (act\i) at (16.05,\y) {\includegraphics[width=1.8cm]{figures/images/hero/act\i.png}};
        }
        \draw[blue!45, line width=0.8pt, -{Latex[length=4pt]}] (15.82,4.2) -- (15.82,0.4);
        \foreach \i/\y in {1/3.85, 2/2.4, 3/0.95} {
            \node[circle, fill=blue!45, text=white, font=\tiny\bfseries, inner sep=1pt] at (15.82,\y) {\i};
        }
        \node[head] at (16.95,4.9) {Actions};
        \draw[line width=0.7pt] (16.05,4.7) -- (17.85,4.7);
    \end{tikzpicture}
    \caption{\methodAbbr{} drives a frozen vision-based policy by touch, shown in simulation for the toolbox scene. Each contact $t$ returns an observation $o_t$ of three tactile images, the end-effector pose $p_t$ (coordinate frame), and the wrench $w_t$ (purple arrows). The belief $b_t$ starts as a pose prior around each location $\mu_i$ (gray contours), each contact narrows the estimate of the object that it touches (colors), and the white outline marks the instructed target. The renderer composites the estimated objects onto the vision-denied tokens $Z^{\circ}$, and once the belief resolves the target at $t = T$, the policy acts on the rendered tokens with unchanged weights.}
    \label{fig:hero}
\end{minipage}\par
\vspace{-0.5\baselineskip}

%% file: sections/abstract.tex
A camera-conditioned robot policy can fail in vision-denied scenes, where its camera cannot observe the object it must manipulate, even if that object remains within reach and touch can sense it. We hypothesize that the visual-token space of a frozen policy can serve as an interface for a sense absent from its training. To test this, we propose \methodAbbr{}, a method that translates active touch into that visual-token space. A tactile world model fuses contact observations into a per-object belief over latent shape and planar pose, selects contacts by expected information gain, and stops once it resolves the task-relevant objects or spends the contact budget. A touch-to-token renderer then composites encoder tokens of the nearest training shape onto the tokens of the vision-denied scene and refines them, and the policy acts on these rendered tokens in place of its encoder's output. \methodAbbr{} trains on meshes, contact data, rendered scenes, and category names of training objects, without task demonstrations or policy updates.
In preliminary simulation experiments with 21 frozen policies spanning vision-language-action models, world-action models, imitation policies, reinforcement learning policies, and latent world models with planners, hiding the objects from the camera reduces every policy to below 3\% task-averaged success, and \methodAbbr{} recovers 47\% to 70\% of each policy's full-vision success rate. On four retrieval scenes in which every method receives approximate object locations, \methodAbbr{} retrieves the named object in 35 of 40 trials on training objects and 25 of 40 on held-out instances, where the strongest of 13 baselines reaches 21 and 8. Without the locations, \methodAbbr{} reaches 34 and 27 of 40. These preliminary results are consistent with this hypothesis.

%% file: sections/section-1-introduction.tex
\section{Introduction}
\label{sec:introduction}

In 1688, William Molyneux asked John Locke whether a person born blind, who knew a cube from a sphere by touch, could tell them apart by sight alone once able to see~\cite{locke1694essay}. An answer came three centuries later, when newly sighted children at first failed to match felt shapes to seen ones, yet matched them days later without practice on the task~\cite{held2011newly}. This result indicates that the correspondence between touch and sight is learned rather than innate, and neuroimaging suggests where the two senses converge. Object-selective regions of the lateral occipital cortex respond to the shape of an object whether it is seen or felt~\cite{amedi2001visuo}. Together, these findings suggest a modality-independent representation of shape, into which learning maps each sense. Robot manipulation poses the reverse problem, namely whether a policy that learned its object representations from camera images can be conditioned on tactile input instead. Pretrained manipulation policies~\cite{kim2025oft,black2024pi0,nvidia2025groot} condition their actions on camera images, so when a drawer front or murky water occludes the task-relevant objects, their visual tokens carry no information about them and their success rates degrade~\cite{li2026liberoocc}, although the objects remain within reach of the robot. We call this condition \emph{vision-denied}. Because the policy receives visual information only as the tokens of its vision encoder, we ask whether it needs to observe the objects at all, or only needs tokens that match what the encoder would output if the objects were visible. Prior work on touch for manipulation leaves this question open (Sec.~\ref{sec:related}). Visuo-tactile policies~\cite{huang2025tactilevla,zhang2025vtla,neote2026n0vtla,higuera2026vtwm} retain the camera to localize objects, vision-to-touch generation~\cite{li2026felt,wu2025vitacgen} requires the camera image, and methods that infer objects from touch either end at a perceptual estimate~\cite{suresh2022midastouch,zhao2023fingerslam,shahidzadeh2024actexplore} or train a dedicated policy~\cite{luo2026blinddexterous}. We know of no prior method that renders touch into the visual-token space of a frozen vision-based policy and executes that policy on the rendered tokens.

We propose \methodAbbr{}, a method that translates active touch into the visual-token space of a frozen policy (Fig.~\ref{fig:hero}), and its design responds to three challenges. The first is the interface, because the frozen policy trained only on the output distribution of its own vision encoder. Since the policy never receives the camera image itself, \methodAbbr{} substitutes tokens that approximate that distribution for the encoder's output. The second is partial observability, because a single contact constrains only a patch of one surface. A tactile world model therefore fuses contact observations into a per-object belief over latent shape and planar pose, selects contacts by expected information gain about the task-relevant objects, and stops once it resolves them or spends the contact budget. The third is missing appearance, because touch measures geometry but not visual appearance. A touch-to-token renderer therefore takes the appearance from encoder tokens of the nearest training shape. It composites them onto the encoder's tokens of the vision-denied scene, applies a learned residual, and normalizes the result to the encoder's feature statistics. These components train on meshes, contact data, rendered scenes, and category names of training objects, so \methodAbbr{} requires neither task demonstrations nor policy updates.

This design rests on three hypotheses, H1 to H3 of Sec.~\ref{sec:experiments}, which our preliminary simulation experiments test in turn. First, a frozen policy can complete its tasks from rendered tokens. On LIBERO~\cite{liu2023libero}, five vision-language-action (VLA) models fall below 2\% task-averaged success under vision denial and recover 58\% to 68\% of their full-vision success rate with \methodAbbr{}. Second, this ability does not depend on the policy class. For 16 further policies from four classes on LIBERO, RoboCasa~\cite{nasiriany2024robocasa}, and Meta-World~\cite{yu2019metaworld}, the recovered fraction lies between 47\% and 70\%. Third, inference in a latent shape space transfers to held-out object instances. On four retrieval scenes in which every method receives approximate object locations, \methodAbbr{} retrieves the named object in 25 of 40 trials on such instances, where the strongest of 13 baselines reaches 8, and in 27 of 40 without the locations. These preliminary results are consistent with the three hypotheses, and component ablations, token updates during execution, unseen object categories, and physical-robot experiments remain for future work (Sec.~\ref{sec:limitations}).

This paper makes the following contributions.
\begin{itemize}
    \item \textbf{A touch interface to frozen policies.} A touch-to-token renderer that expresses object estimates obtained by touch in the visual-token space of a frozen policy.
    \item \textbf{Active touch perception of hidden objects.} A tactile world model integrated with the renderer, whose belief over hidden objects selects the contacts and supplies the shape and pose that the renderer needs.
    \item \textbf{Evidence of policy reuse.} Preliminary simulation experiments with 21 frozen policies from five classes and 13 baselines, in which \methodAbbr{} recovers 47\% to 70\% of the full-vision success rate.
\end{itemize}

%% file: sections/section-2-related-work.tex
\section{Related Work}
\label{sec:related}

\paragraph{Touch in pretrained policies}
Tactile-VLA~\cite{huang2025tactilevla}, VTLA~\cite{zhang2025vtla}, and DreamTacVLA~\cite{ye2025dreamtacvla} fine-tune a pretrained VLA with tactile input, $\tau$~\cite{cheng2026tau} fuses a learned tactile representation with the vision-language features, $\mathcal{N}_0$-VTLA~\cite{neote2026n0vtla} conditions the action expert on predicted tactile latents, VT-WM~\cite{higuera2026vtwm} learns a visuo-tactile world model, and TLA~\cite{hao2025tla} trains a tactile-language-action model for peg-in-hole assembly. These methods improve contact-rich manipulation, and each trains its policy or world model on tactile data. A second group leaves the pretrained policy unchanged and corrects its actions. ViTaL~\cite{wu2026vital} steers the actions of a frozen base policy at inference time, ViTaR~\cite{wang2026vitar} selects and scales bounded residual corrections on top of a frozen VLA, and VLA-Touch~\cite{bi2025vlatouch} refines the actions of a VLA with a tactile diffusion controller without fine-tuning it. In this group, the frozen policy still computes its actions from the camera tokens of the scene, so touch can correct a motion but cannot inform the policy of an object that those tokens do not contain. A third group, the closest to \methodAbbr{}, enters the policy through its visual input. Visible Touch~\cite{dogan2026visibletouch} renders tactile cues into the camera image, and TAP-VLA~\cite{vandermerwe2026tapvla} overlays tactile shear fields as vectors on the RGB images that the policy consumes. Both draw the contact signal itself onto an image in which the camera observes the scene. In contrast, \methodAbbr{} infers the shape and pose of the hidden objects from touch, optionally starting from unlabeled object locations, writes the visual tokens of those objects into the output of the vision encoder instead of drawing contact signals on its input, uses the camera image only for the tokens of the vision-denied scene, and never trains the policy on tactile data.

\paragraph{Content injection into pretrained policies}
Recent work adds content to a pretrained policy at its internal interfaces. PVI~\cite{zhang2026pvi} injects auxiliary visual features into a pretrained action expert through zero-initialized residual pathways and fine-tunes in a single stage, G$^3$VLA~\cite{peng2026g3vla} injects calibrated camera geometry into the visual-token stream of a pretrained VLA, IVRA~\cite{park2026ivra} injects affinity hints from the policy's own vision encoder into a language-model layer with all parameters fixed, and SPECTRA-VLA~\cite{hsu2026spectravla} adds learned hyperspectral residuals to the visual tokens of a VLA whose vision encoder and action decoder remain frozen, which supplies the model with a sense absent from its training. This work indicates that a pretrained policy can use content written into its visual tokens, and \methodAbbr{} builds on that premise and uses a zero-initialized residual in its renderer. \methodAbbr{} differs in three respects. First, each of these methods computes the injected content from an image of the scene or from the calibration of its cameras, so the content already aligns with the token grid, whereas a contact carries no image coordinates, and \methodAbbr{} must infer which object a contact touched, its shape, and its pose before it can place a token. Second, these methods add content to tokens that already describe the object, whereas \methodAbbr{} supplies the object tokens at grid positions where the encoder output describes only the occluder. Third, SPECTRA-VLA reports recognition accuracy from the outputs of the frozen decoder, whereas we execute frozen policies in closed loop on the substituted tokens.

\paragraph{Cross-modal representation and generation}
UniTouch~\cite{yang2024unitouch} aligns tactile embeddings with pretrained image embeddings, which indicates that touch and vision share recoverable structure, and passes them to frozen vision-language models for question answering, although no robot policy consumes the aligned representation. An aligned embedding describes what the sensor touched but not where the object lies in the view of a camera, which a manipulation policy requires. Yang et al.~\cite{yang2023touchvision} generate images from touch with latent diffusion, without a robot policy. Conversely, FELT~\cite{li2026felt} and ViTacGen~\cite{wu2025vitacgen} generate tactile observations from camera images for manipulation and therefore require the image. \methodAbbr{} generates in the direction from touch to vision, and it generates the encoder tokens of the policy, placed at the image positions of the estimated object poses, rather than images.

\paragraph{Active touch perception and manipulation}
Tactile sensing supports object inference with little or no visual input. Tac2Pose~\cite{bauza2023tac2pose} estimates object pose from the first touch, MidasTouch~\cite{suresh2022midastouch} maintains a pose distribution from tactile observations, FingerSLAM~\cite{zhao2023fingerslam} localizes and reconstructs unknown objects from visuo-tactile feedback, and Zheng et al.~\cite{zheng2026bayesian} fuse force-torque and tactile sensing in a particle filter for object recognition and 6D pose estimation. Active tactile perception selects the next contact by learned exploration~\cite{shahidzadeh2024actexplore,schneider2025tactilemnist}, by tree search~\cite{zhang2017mcts}, or by the informativeness of the next touch under the current belief~\cite{zheng2026bayesian}. Several methods also act without vision. TACTFUL~\cite{kamtikar2026tactful} learns an exploration policy that locates and identifies objects in confined workspaces by tactile reconstruction, GLoTouch~\cite{li2026glotouch} searches for an object, recognizes it against a given 3-D model of the target, and grasps it without external vision, Bartunek et al.~\cite{bartunek2026noneed} locate and grasp objects with a robot arm covered in sensitive skin, and blind dexterous grasping~\cite{luo2026blinddexterous} trains a touch-only policy. The tactile world model of \methodAbbr{} follows this line of belief-based perception and contact selection. Each of these methods ends at a perceptual estimate or acts through a controller designed or trained for touch, whereas \methodAbbr{} renders its estimate into the visual tokens of a pretrained policy, which reuses the manipulation behavior of that policy without retraining.

We know of no prior method that combines the three properties of \methodAbbr{}, namely object tokens inferred from contact alone, substitution of these tokens at the output of the policy's vision encoder, and closed-loop execution by a policy whose parameters never change.

%% file: sections/section-3-problem.tex
\section{Problem Statement}
\label{sec:problem}

\paragraph{Policy and visual-token space}
We consider a pretrained policy $\pi$ with a vision encoder $E_v$. At each control step, $E_v$ maps the camera images $I$ to a token map $Z = E_v(I) \in \mathbb{R}^{N \times d}$ of $N$ spatial tokens with dimension $d$, and $\pi$ maps $(Z, g, q)$ to an action $a$, where $q$ is the proprioceptive state and $g$ is the task specification. The specification $g$ is a language instruction, a goal observation that enters through $E_v$, or the fixed task for which $\pi$ was trained. For a policy whose image encoder ends in a pooled or flattened vector, we take $E_v$ to be that encoder up to the last layer whose output is indexed by image location, and we assign the remaining layers to $\pi$. We call the set of token maps that $E_v$ produces on the training distribution of $\pi$ the \emph{visual-token space} of $\pi$.

\paragraph{Scene}
The workspace contains $M$ task-relevant objects, and object $i$ has shape $m_i$ and pose $\xi_i \in SE(3)$. The scene state is $\sigma = \{(m_i, \xi_i)\}_{i=1}^{M}$. An object is either a member of a training set $\mathcal{O}_{\mathrm{train}}$ or a \emph{held-out instance}, which is absent from all training data but belongs to a category represented in $\mathcal{O}_{\mathrm{train}}$.

\paragraph{Vision-denied condition}
With full vision, $I$ depends on $\sigma$, and $\pi$ attains the success rate $S^{\star}(\pi, g)$ that Eq.~\eqref{eq:objective} defines. In the vision-denied condition, an occluder or an opaque medium removes that dependence for every camera input of $\pi$, including a goal observation, so that the images $I^{\circ}$ satisfy $p(I^{\circ} \mid \sigma) = p(I^{\circ})$. The tokens $Z^{\circ} = E_v(I^{\circ})$ are then independent of $\sigma$, so $\pi$ receives no information about $\sigma$ through its visual input. We denote the resulting success rate by $S^{\circ}(\pi, g)$. The condition holds from the start of the episode through exploration, and it may cease to hold once $\pi$ moves an object into view. The images $I^{\circ}$ and their tokens remain available throughout.

\paragraph{Contact observations}
The robot carries tactile sensors on its end effector and may execute exploratory contacts before $\pi$ acts. The $t$-th contact $c_t$ is an end-effector motion that touches the scene, and it returns an observation $o_t = (\mathbf{T}_t, p_t, w_t)$, which comprises the tactile images $\mathbf{T}_t$ from all sensors, the end-effector poses and gripper apertures $p_t$, and the wrenches $w_t$ recorded during the motion. Two kinds of side information are optional, and Sec.~\ref{sec:experiments} states when we give each. The first is an approximate location $\mu_i \in \mathbb{R}^3$ of each object, an unlabeled point that specifies neither the identity of the object nor its shape or orientation. The second is the specification $g$ itself, which the method may receive before exploration to direct it.

\paragraph{Assumptions}
We make six assumptions.
\begin{itemize}
    \item[\textbf{A1}] \emph{Frozen policy.} The weights of $E_v$ and $\pi$ are fixed. A method may evaluate and differentiate both, but may neither update them nor extend them with trainable parameters.
    \item[\textbf{A2}] \emph{Rigid objects.} Every object is rigid, and $\sigma$ changes during exploration only through displacements that the exploratory contacts cause.
    \item[\textbf{A3}] \emph{Contact budget.} At most $K$ exploratory contacts precede the first action of $\pi$, not counting the taps that locate the objects without the $\mu_i$ (Sec.~\ref{sec:method-encoder}).
    \item[\textbf{A4}] \emph{Intact proprioception.} The state $q$ is available and uncorrupted in every condition.
    \item[\textbf{A5}] \emph{Task-agnostic training.} Learned components may train on meshes, contact observations, rendered images, and category names of $\mathcal{O}_{\mathrm{train}}$ at known shape and pose, and may query $E_v$ and $\pi$ under A1. They use no demonstration of any task.
    \item[\textbf{A6}] \emph{Calibrated cameras.} A method receives the intrinsics of every camera of $\pi$ and its pose relative to the robot.
\end{itemize}

\paragraph{Objective}
The problem is to make the frozen policy $\pi$ complete its task in the vision-denied condition by touch. A method chooses the exploratory contacts, each $c_{t+1}$ from $o_{1:t}$ and the available side information, stops within the budget of A3, and conditions $\pi$ on the resulting contact observations. The task is complete when the scene state enters the set $\mathcal{G}_g$ of states that satisfy $g$ within a horizon of $k_{\max}$ control steps. The objective is to maximize, subject to A1 to A6, the success rate
\begin{equation}
    S(\pi, g) = \Pr\big[\, \exists\, k \leq k_{\max} : \sigma_k \in \mathcal{G}_g \,\big],
    \label{eq:objective}
\end{equation}
where $\sigma_k$ is the scene state at control step $k$ under the actions $a_k$ of $\pi$, and the probability is over initial scene states. $S^{\star}$ and $S^{\circ}$ are the same probability under the actions $\pi(Z_k, g, q_k)$ and $\pi(Z^{\circ}_k, g, q_k)$. We report $S$ together with $S^{\circ}$ and $S^{\star}$, and the recovered fraction $S / S^{\star}$.

%% file: figures/architecture.tex
\begin{figure*}[!t]
    \centering
    \resizebox{\textwidth}{!}{
    \providecommand{\firebadge}[1]{\fill[white] (#1.north east) circle [radius=0.15cm]; \pic[scale=0.18] at ([yshift=-0.11cm]#1.north east) {fire};}
    \providecommand{\snowbadge}[1]{\fill[white] (#1.north east) circle [radius=0.15cm]; \pic[scale=0.18] at (#1.north east) {snow};}
    \begin{tikzpicture}[
        x=1cm, y=1cm,
        img/.style={inner sep=0pt, outer sep=0pt},
        lbl/.style={font=\scriptsize, align=center, inner sep=1pt},
        tny/.style={font=\tiny, align=center, inner sep=1pt},
        eqn/.style={font=\scriptsize, align=center, inner sep=1pt},
        ttl/.style={font=\footnotesize\bfseries, inner sep=1pt},
        flow/.style={-{Latex[length=4pt]}, line width=0.7pt},
        card/.style={rounded corners=3pt, line width=0.6pt},
        mod/.style={draw=teal!60!black, fill=teal!12, rounded corners=2pt, line width=0.6pt, align=center, font=\scriptsize, inner sep=2pt},
        modP/.style={mod, draw=orange!55!black, fill=orange!12},
        modA/.style={mod, draw=blue!55!cyan!80!black, fill=blue!55!cyan!10},
        modG/.style={mod, draw=green!45!black, fill=green!55!black!10},
        btl/.style={font=\scriptsize\bfseries, inner sep=1pt, align=center},
        modV/.style={mod, draw=violet!70!black, fill=violet!9},
        modB/.style={mod, draw=blue!55!cyan!80!black, fill=blue!55!cyan!10},
        modO/.style={mod, draw=orange!70!black, fill=orange!12},
        opbox/.style={mod, draw=gray!70!black, fill=white},
        modT/.style={mod, draw=teal!60!black, fill=teal!10},
        modM/.style={mod, draw=magenta!55!black, fill=magenta!8},
        chipin/.style={draw=gray!70!black, fill=gray!6, rounded corners=2pt, line width=0.6pt, font=\scriptsize, inner sep=3pt},
        note/.style={font=\tiny, align=center, inner sep=1pt, text=gray!35!black},
        frzmod/.style={draw=gray!70!black, fill=gray!14, rounded corners=2pt, line width=0.6pt, densely dashed},
        op/.style={draw=gray!70!black, fill=white, circle, line width=0.6pt, inner sep=0pt},
        tok/.style={draw=teal!60!black, fill=teal!45, line width=0.4pt},
        blk/.style={circle, draw, line width=0.7pt, font=\scriptsize\bfseries, inner sep=1.2pt},
        fire/.pic={
            \fill[orange!85!red] (0,0) .. controls (-0.35,0) and (-0.5,0.35) .. (-0.38,0.62) .. controls (-0.32,0.5) and (-0.25,0.48) .. (-0.2,0.55) .. controls (-0.25,0.85) and (-0.05,1.1) .. (0.12,1.25) .. controls (0.08,1.0) and (0.22,0.9) .. (0.3,0.75) .. controls (0.5,0.45) and (0.4,0) .. (0,0) -- cycle;
            \fill[yellow!85!orange] (0,0.06) .. controls (-0.2,0.06) and (-0.25,0.3) .. (-0.05,0.55) .. controls (0,0.45) and (0.05,0.45) .. (0.08,0.6) .. controls (0.25,0.4) and (0.2,0.06) .. (0,0.06) -- cycle;
        },
        snow/.pic={
            \foreach \a in {0,60,...,300} {
                \draw[blue!65!cyan, line width=0.55pt, line cap=round, rotate=\a] (0,0) -- (0,0.6) (0,0.36) -- (0.17,0.52) (0,0.36) -- (-0.17,0.52);
            }
        },
        frm/.style={densely dashed, rounded corners=5pt, line width=0.7pt, gray!70!black},
        bt/.style={font=\footnotesize\bfseries, fill=white, inner sep=2pt, anchor=west},
        frz/.style={frzmod, solid, densely dashed, align=center, font=\scriptsize, inner sep=2pt},
        wire/.style={-{Latex[length=4pt]}, line width=0.7pt, rounded corners=3pt},
    ]

      \begin{scope}[shift={(0,10.1)}]
        \draw[frm] (0,0) rectangle (9.6,8.3);
        \node[bt] at (0.25,8.3) {\textcircled{\scriptsize 1}\ Touch Acquisition};

        \fill[blue!6, card] (0.2,5.45) rectangle (2.9,8.0);
        \draw[card, draw=blue!55!black] (0.2,5.45) rectangle (2.9,8.0);
        \node[ttl, text=blue!55!black] at (1.55,7.76) {A\ \ Location prior};
        \node[img] at (1.55,6.92) {\includegraphics[width=2.1cm]{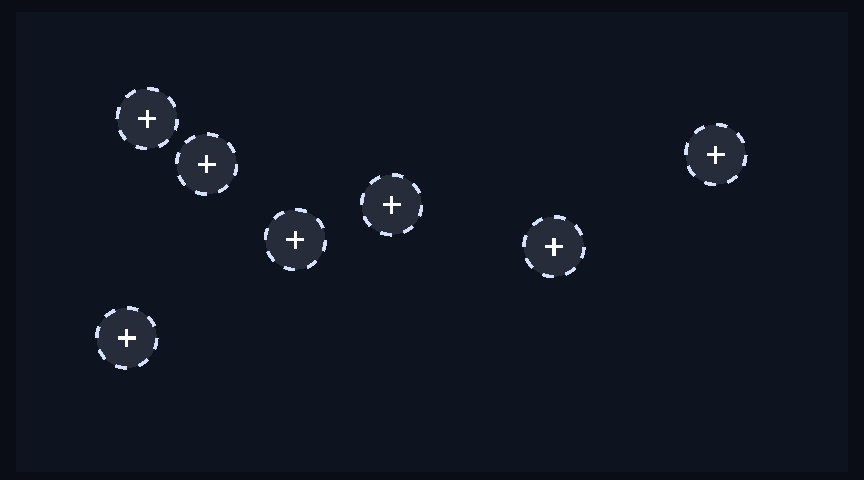}};
        \node[lbl] at (1.55,6.08) {$\{\mu_j\}_{j=1}^{J}$, std.\ $\sigma_c$};
        \node[lbl, text=blue!55!black] at (1.55,5.7) {height field skipped};

        \fill[teal!7, card] (3.1,5.45) rectangle (9.4,8.0);
        \draw[card, draw=teal!60!black] (3.1,5.45) rectangle (9.4,8.0);
        \node[ttl, text=teal!60!black] at (6.25,7.76) {B\ \ Lattice probing};
        \node[img] (taps) at (4.2,6.92) {\includegraphics[width=1.85cm]{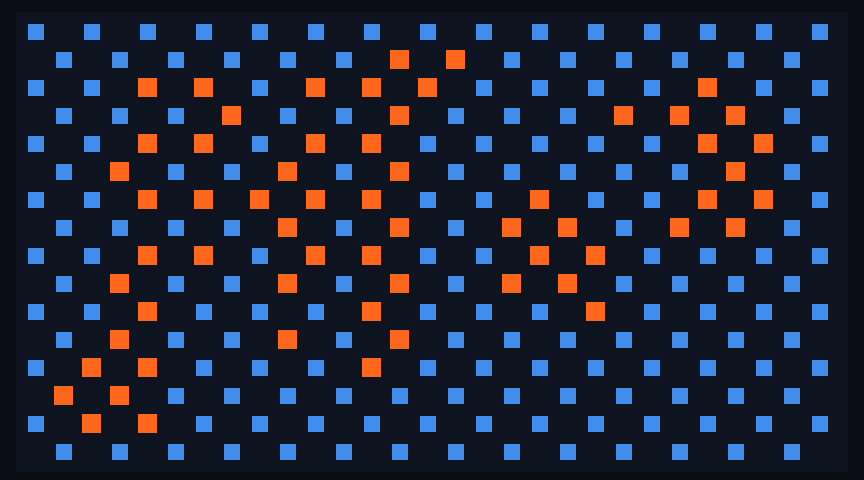}};
        \node[img] (hf) at (6.25,6.92) {\includegraphics[width=1.85cm]{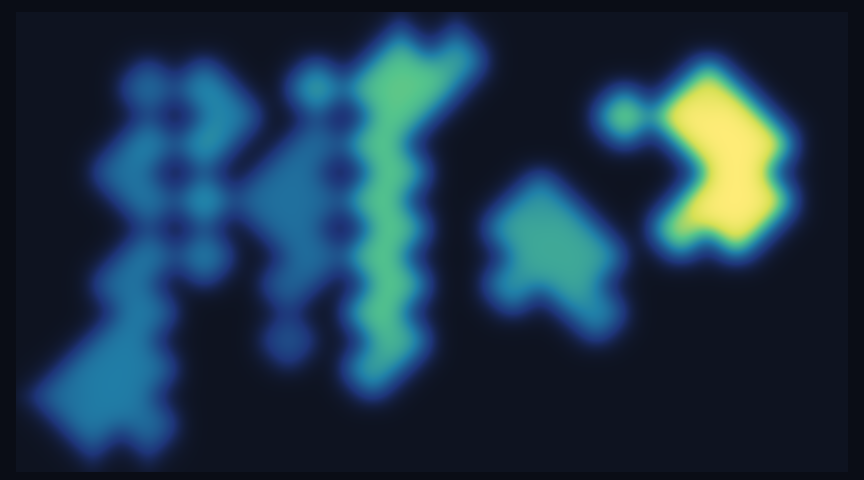}};
        \node[img] (cc) at (8.3,6.92) {\includegraphics[width=1.85cm]{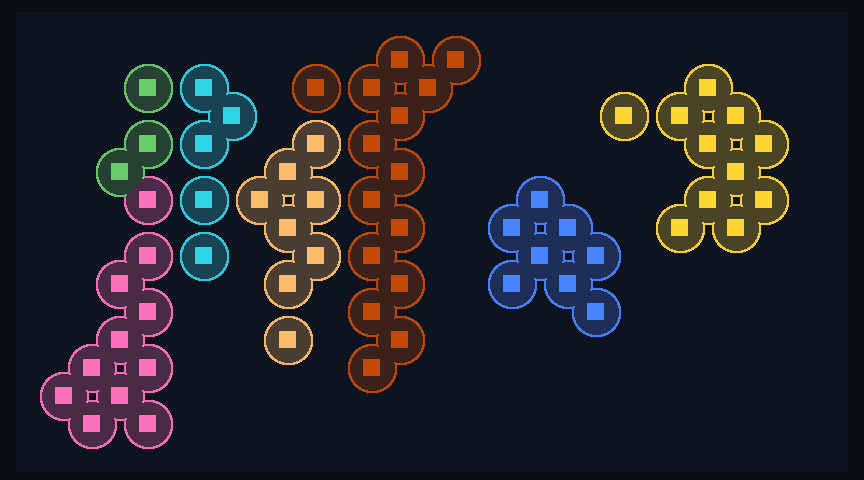}};
        \draw[flow] (taps.east) -- (hf.west);
        \draw[flow] (hf.east) -- (cc.west);
        \node[lbl] at (4.2,6.1) {taps on $\Lambda$};
        \node[lbl] at (4.2,5.72) {5\,cm,\ $t \leq T_0$};
        \node[lbl] at (6.25,6.1) {height field $h(x)$};
        \shade[left color={rgb,255:red,30;green,52;blue,120}, right color={rgb,255:red,255;green,236;blue,120}, middle color={rgb,255:red,84;green,196;blue,140}] (5.65,5.66) rectangle (6.85,5.78);
        \node[lbl, anchor=east] at (5.6,5.72) {0};
        \node[lbl, anchor=west] at (6.9,5.72) {$h$};
        \node[lbl] at (8.3,6.1) {components};
        \node[lbl] at (8.3,5.72) {$\{h(x) > h_0\}$};
        \draw[flow, draw=blue!55!black] (1.55,5.45) -- (1.55,5.15);
        \draw[flow, draw=teal!60!black] (7.5,5.45) -- (7.5,5.15);

        \fill[gray!12, card] (0.2,4.6) rectangle (9.4,5.15);
        \draw[card, draw=gray!70!black] (0.2,4.6) rectangle (9.4,5.15);
        \draw[line width=0.4pt, gray!70!black] (2.9,4.6) -- (2.9,5.15) (5.6,4.6) -- (5.6,5.15);
        \node[lbl] at (1.55,4.875) {$C_j = B(\mu_j, r)$};
        \node[ttl] at (4.25,4.875) {Clusters $\{C_j\}$};
        \node[lbl] at (7.5,4.875) {$C_j = \mathrm{CC}_j\{x \in \Lambda : h(x) > h_0\}$};

        \draw[densely dashed, rounded corners=4pt, line width=0.7pt, orange!85!black] (0.15,0.2) rectangle (9.45,4.32);
        \node[lbl, anchor=east, text=orange!85!black] at (9.3,4.08) {\textbf{Active touch loop},\ \ $t = T_0 + 1, \ldots, T \leq T_0 + K$};
        \draw[flow] (4.25,4.6) -- (4.25,3.8);
        \foreach \xa/\xb/\c in {0.3/4.3/orange, 4.5/9.3/gray} {
            \fill[\c!14, card] (\xa,0.4) rectangle (\xb,1.25);
            \draw[card, draw=\c!70!black] (\xa,0.4) rectangle (\xb,3.8);
            \draw[line width=0.4pt, draw=\c!70!black] (\xa,1.25) -- (\xb,1.25);
        }
        \node[ttl] at (2.3,3.58) {Contact primitives};
        \foreach \i/\x/\n in {1/0.97/tap, 2/2.3/stroke, 3/3.63/{pinch-slide}} {
            \node[img] at (\x,2.7) {\includegraphics[width=1.2cm]{figures/images/architecture/trail\i.png}};
            \node[lbl] at (\x,1.9) {\n};
        }
        \node[eqn] at (2.3,1.03) {$c_t = (u_t, x_{1:F})$,\ \ $F = 8$};
        \node[eqn] at (2.3,0.64) {$u_t \in \{\text{tap},\, \text{stroke},\, \text{pinch-slide}\}$};

        \node[ttl] at (6.9,3.58) {Contact observation $o_t$};
        \foreach \s/\y/\n in {L/3.1/L, R/2.68/R, T/2.26/tip} {
            \node[lbl, anchor=east] at (5.08,\y) {\n};
            \foreach \k in {1,...,8} {
                \node[img, draw=white, line width=0.4pt] at (4.95+0.3*\k,\y) {\includegraphics[width=0.28cm]{figures/images/architecture/gs\s\k.png}};
            }
        }
        \draw[-{Latex[length=3pt]}, line width=0.5pt, gray!60!black] (5.1,1.9) -- (7.52,1.9);
        \node[lbl, fill=white, inner sep=1.5pt] at (6.3,1.9) {$f = 1, \ldots, F$};
        \node[img] at (8.42,2.55) {\includegraphics[height=1.6cm]{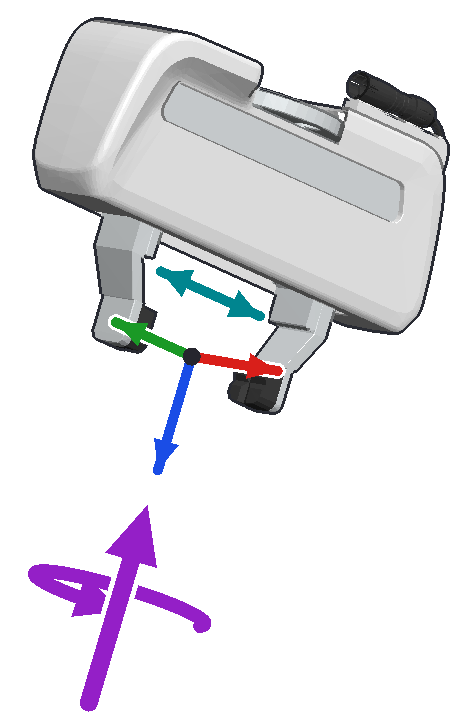}};
        \node[lbl, text=violet!80!black] at (8.72,1.9) {$w_f$};
        \node[lbl, text=teal!70!black] at (7.86,2.72) {$\delta_f$};
        \node[lbl] at (8.66,2.3) {$p_f$};
        \node[eqn] at (6.9,1.03) {$o_t = (\mathbf{T}_t, p_t, w_t)$,\ \ $\mathbf{T}_t = \{I^{s}_{f}\}$};
        \node[eqn] at (6.9,0.64) {$p_t = \{(p_f, \delta_f)\}$,\ \ $w_t = \{w_f\}$};
        \draw[flow] (4.3,2.5) -- (4.5,2.5);
      \end{scope}

      \begin{scope}[shift={(10.6,10.1)}]
        \draw[frm] (0,0) rectangle (10.4,8.3);
        \node[bt] at (0.25,8.3) {\textcircled{\scriptsize 2}\ Tactile Encoder};
        \node[fill=white, inner sep=2pt, anchor=east, font=\scriptsize] at (10.15,8.3) {\tikz[baseline=-0.6ex]{\pic[scale=0.17] at (0,-0.1) {fire};}\ trained\ \ \ \tikz[baseline=-0.6ex]{\pic[scale=0.17] at (0,0) {snow};}\ frozen\ \ \ \tikz[baseline=-0.6ex]{\draw[line width=0.6pt, gray!70!black] (0,0) circle [radius=0.1cm];}\ no weights};

        \draw[card, draw=gray!70!black, fill=gray!6] (0.2,7.75) rectangle (10.0,8.12);
        \node[lbl] at (5.1,7.935) {Contact observation $o_t = (\mathbf{T}_t, p_t, w_t)$ and primitive $u_t$, frame $f$};

        \foreach \xa/\xb/\yt/\c/\cs in {0.2/2.5/7.55/orange!55!black/orange!16, 2.7/4.8/5.3/blue!55!cyan!80!black/blue!55!cyan!14, 5.0/10.0/5.3/green!45!black/green!55!black!14} {
            \fill[\cs, rounded corners=3pt] (\xa,2.4) rectangle (\xb,3.6);
            \draw[card, draw=\c] (\xa,2.4) rectangle (\xb,\yt);
            \draw[line width=0.4pt, draw=\c] (\xa,3.6) -- (\xb,3.6);
        }
        \node[img] at (1.35,6.85) {\includegraphics[height=1.2cm]{figures/images/architecture/obs.png}};
        \foreach \y/\t in {5.83/{$p_f \in \mathbb{R}^{9}$}, 5.47/{$w_f \in \mathbb{R}^{6}$}, 5.11/{$\delta_f \in \mathbb{R}$}, 4.75/{$u_t \in \{0,1\}^{3}$}} {
            \draw[line width=0.5pt, orange!55!black, fill=orange!8] (0.5,\y) rectangle (2.2,\y+0.36);
            \node[lbl] at (1.35,\y+0.18) {\t};
        }
        \node[modP, minimum width=1.7cm, minimum height=0.55cm] (mlp) at (1.35,4.2) {MLP, $19 \rightarrow 256$};
        \node[btl, text=orange!55!black] at (1.35,3.28) {Proprioception\\[-1pt]branch};
        \node[eqn] at (1.35,2.68) {$\eta_f \in \mathbb{R}^{256}$};

        \draw[card, draw=gray!70!black, fill=white] (2.7,6.65) rectangle (10.0,7.55);
        \node[ttl, anchor=west] at (2.82,7.37) {Reference subtraction};
        \node[eqn, anchor=east] at (9.88,7.37) {$\Delta I^{s}_{f} = I^{s}_{f} - I_{\mathrm{ref}}$};
        \node[lbl] at (3.25,6.95) {$I^{s}_{f}$};
        \foreach \s/\x in {L/3.75, R/4.25, T/4.75} {
            \node[img] at (\x,6.95) {\includegraphics[width=0.4cm]{figures/images/architecture/in\s.png}};
            \node[img] at (\x+4.05,6.95) {\includegraphics[width=0.4cm]{figures/images/architecture/d\s.png}};
        }
        \node[op, minimum size=0.32cm, font=\scriptsize] at (5.4,6.95) {$-$};
        \node[img] at (6.0,6.95) {\includegraphics[width=0.4cm]{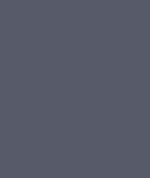}};
        \node[lbl] at (6.6,6.95) {$I_{\mathrm{ref}}$};
        \node[font=\small] at (7.25,6.95) {$=$};
        \node[lbl] at (9.5,6.95) {$\Delta I^{s}_{f}$};

        \draw[frzmod] (2.7,5.6) rectangle (10.0,6.4);
        \node[ttl, anchor=west] at (2.82,6.19) {Sparsh ViT-B/16};
        \node[mod, anchor=east, inner sep=2pt] (lora) at (9.45,6.17) {\hspace*{0.28cm}LoRA, rank 8};
        \pic[scale=0.16] at ([xshift=0.19cm,yshift=-0.1cm]lora.west) {fire};
        \node[eqn] at (6.35,5.8) {$\Delta I^{s}_{f} \;\rightarrow\; 196 \times 768$ patch tokens per sensor};
        \fill[white] (9.85,6.4) circle [radius=0.15cm]; \pic[scale=0.18] at (9.85,6.4) {snow};

        \node[modA, minimum width=1.6cm, minimum height=0.7cm] (proj) at (3.75,4.82) {Projection\\[-1pt]$768 \rightarrow 256$};
        \node[img, draw=white, line width=0.6pt] at (3.42,3.98) {\includegraphics[width=0.5cm]{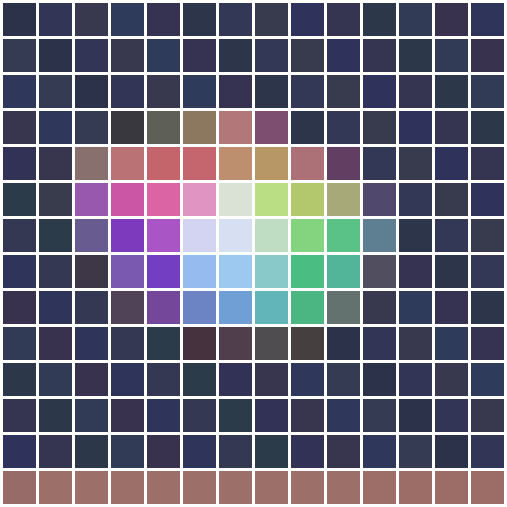}};
        \node[img, draw=white, line width=0.6pt] at (3.75,3.94) {\includegraphics[width=0.5cm]{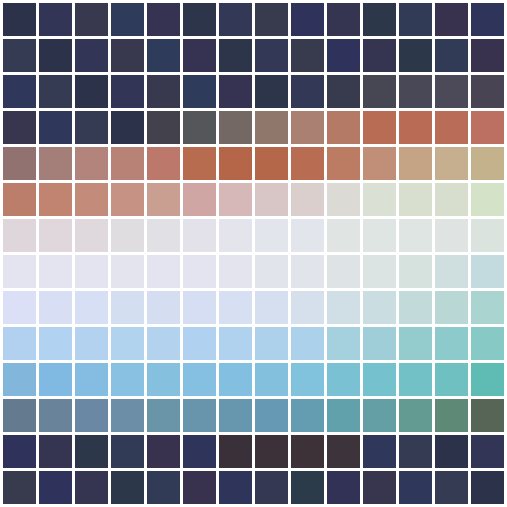}};
        \node[img, draw=white, line width=0.6pt] at (4.08,3.9) {\includegraphics[width=0.5cm]{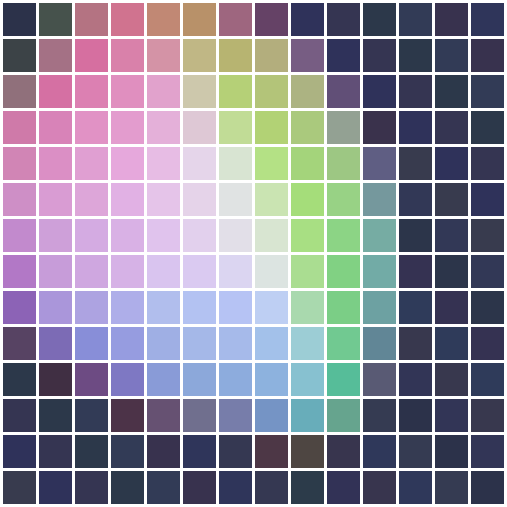}};
        \node[btl, text=blue!55!cyan!80!black] at (3.75,3.28) {Gel-token branch};
        \node[eqn] at (3.75,2.8) {$A_f \in \mathbb{R}^{588 \times 256}$};

        \node[modG, minimum width=0.9cm, minimum height=0.8cm] (dh) at (5.53,4.55) {Depth\\head};
        \node[img] (dep) at (6.48,4.55) {\includegraphics[width=0.6cm]{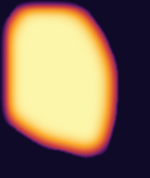}};
        \node[op, minimum size=0.58cm, font=\scriptsize] (bp) at (7.27,4.55) {$\Pi^{-1}$};
        \node[img] (cld) at (8.27,4.55) {\includegraphics[width=1.05cm]{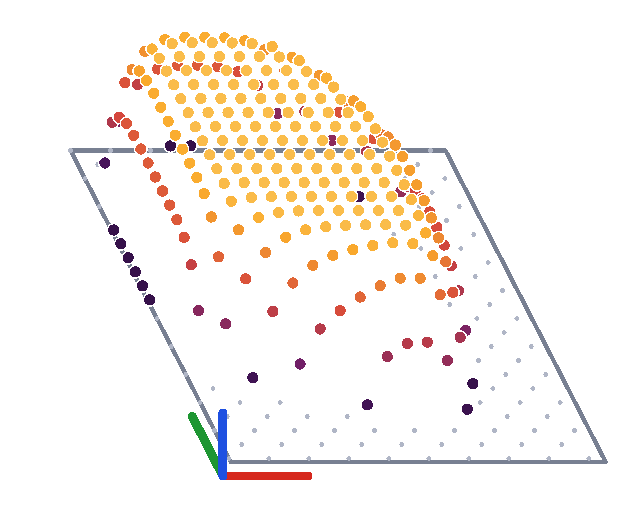}};
        \node[modG, minimum width=0.95cm, minimum height=0.8cm] (pn) at (9.46,4.55) {Point-\\Net++};
        \draw[flow, draw=green!45!black] (dh) -- (dep);
        \draw[flow, draw=green!45!black] (dep) -- (bp);
        \draw[flow, draw=green!45!black] (bp) -- (cld);
        \draw[flow, draw=green!45!black] (cld) -- (pn);
        \node[lbl] at (6.48,5.12) {$D^{s}_{f}$};
        \node[lbl] at (8.27,5.12) {$\mathcal{P}_f$ + PE};
        \node[lbl] at (5.53,3.86) {U-Net};
        \node[lbl] at (7.27,3.86) {back-projection};
        \node[lbl] at (9.38,3.86) {64 tokens};
        \node[btl, text=green!45!black] at (7.5,3.4) {Geometry branch};
        \node[eqn] at (7.5,3.04) {$\mathcal{P}_f = \{x\}$,\ \ $x = H^{s}(p_f)\,\Pi^{-1}[u, v, D^{s}_{f}]^{\top}$};
        \node[eqn] at (7.5,2.66) {$G_f = \mathrm{PointNet}(\mathcal{P}_f) \in \mathbb{R}^{64 \times 256}$};

        \draw[mod] (0.2,1.3) rectangle (10.0,2.1);
        \node[ttl, anchor=west] at (0.32,1.89) {Cross-attention fusion};
        \node[eqn, anchor=west] at (0.32,1.51) {$e_f = \mathrm{XAttn}\big({\color{orange!55!black}\eta_f},\ [{\color{blue!55!cyan!80!black}A_f};\, {\color{green!45!black}G_f}]\big) \in \mathbb{R}^{256}$};
        \node[lbl, anchor=east] at (5.82,1.88) {Q};
        \draw[line width=0.4pt, draw=orange!55!black, fill=orange!45] (5.9,1.77) rectangle (6.12,1.99);
        \node[lbl, anchor=east] at (5.82,1.5) {K, V};
        \foreach \i in {0,1,2,3} { \draw[line width=0.4pt, draw=blue!55!cyan!80!black, fill=blue!55!cyan!40] (5.9+0.26*\i,1.39) rectangle (6.12+0.26*\i,1.61); }
        \foreach \i in {0,1,2} { \draw[line width=0.4pt, draw=green!45!black, fill=green!55!black!40] (7.02+0.26*\i,1.39) rectangle (7.24+0.26*\i,1.61); }
        \draw[draw=teal!60!black, fill=white, rounded corners=2pt, line width=0.6pt] (8.05,1.37) rectangle (9.35,2.03);
        \node[lbl] at (8.7,1.7) {multi-head\\[-1pt]attention};
        \draw[flow, line width=0.5pt] (6.12,1.88) -- (8.05,1.88);
        \draw[flow, line width=0.5pt] (7.76,1.5) -- (8.05,1.5);
        \draw[tok] (9.6,1.59) rectangle (9.82,1.81);
        \draw[flow, line width=0.5pt] (9.35,1.7) -- (9.6,1.7);
        \fill[white] (9.85,2.1) circle [radius=0.15cm]; \pic[scale=0.18] at (9.85,1.99) {fire};

        \draw[mod] (0.2,0.2) rectangle (10.0,1.0);
        \node[ttl, anchor=west] at (0.32,0.79) {Temporal transformer};
        \node[eqn, anchor=west] at (0.32,0.41) {$f_t = \mathrm{TF}(e_{1:F}) \in \mathbb{R}^{256}$};
        \foreach \i in {0,...,7} { \draw[tok] (4.4+0.26*\i,0.49) rectangle (4.62+0.26*\i,0.71); }
        \node[lbl, anchor=east] at (4.35,0.6) {$e_{1:F}$};
        \foreach \k in {2,1,0} {
            \draw[draw=teal!60!black, fill=white, rounded corners=2pt, line width=0.6pt] (6.95+0.05*\k,0.3+0.05*\k) rectangle (9.2+0.05*\k,0.8+0.05*\k);
        }
        \foreach \r in {0,...,3} { \foreach \c in {0,...,3} {
            \ifnum\c>\r \draw[line width=0.25pt, gray!60] (7.05+0.1*\c,0.65-0.1*\r) rectangle (7.15+0.1*\c,0.75-0.1*\r);
            \else \draw[line width=0.25pt, gray!60, fill=teal!55] (7.05+0.1*\c,0.65-0.1*\r) rectangle (7.15+0.1*\c,0.75-0.1*\r); \fi
        } }
        \node[lbl, anchor=west] at (7.52,0.55) {causal, $\times 4$};
        \draw[flow, line width=0.5pt] (6.48,0.6) -- (6.95,0.6);
        \draw[line width=0.4pt, draw=teal!60!black, fill=teal!80!black] (9.6,0.49) rectangle (9.82,0.71);
        \draw[flow, line width=0.5pt] (9.3,0.6) -- (9.6,0.6);
        \fill[white] (9.85,1.0) circle [radius=0.15cm]; \pic[scale=0.18] at (9.85,0.89) {fire};

        \draw[flow, draw=orange!55!black] (1.35,7.75) -- (1.35,7.55);
        \draw[flow] (6.35,7.75) -- (6.35,7.55);
        \draw[flow, draw=orange!55!black] (1.35,4.75) -- (mlp.north);
        \draw[flow, draw=orange!55!black] (mlp.south) -- (1.35,3.62);
        \draw[flow] (8.3,6.65) -- (8.3,6.4);
        \draw[flow, draw=blue!55!cyan!80!black] (3.75,5.6) -- (proj.north);
        \draw[flow, draw=blue!55!cyan!80!black] (proj.south) -- (3.75,4.27);
        \draw[flow, draw=green!45!black] (5.53,5.6) -- (dh.north);
        \draw[flow, draw=orange!55!black] (1.35,2.4) -- (1.35,2.1);
        \draw[flow, draw=blue!55!cyan!80!black] (3.75,2.4) -- (3.75,2.1);
        \draw[flow, draw=green!45!black] (7.5,2.4) -- (7.5,2.1);
        \draw[flow] (5.1,1.3) -- (5.1,1.0) node[lbl, pos=0.5, right] {$e_f$, one per frame};
        \firebadge{mlp} \firebadge{proj} \firebadge{dh} \firebadge{pn}
      \end{scope}

      \begin{scope}[shift={(0,4.55)}]
        \draw[frm] (0,0) rectangle (21.0,4.8);
        \node[bt] at (4.4,4.8) {\textcircled{\scriptsize 3}\ Tactile World Model and Active Touch};
        \foreach \xa/\xb/\c/\cs in {0.2/7.7/violet!70!black/violet!12, 7.9/14.1/blue!55!cyan!80!black/blue!55!cyan!13, 14.3/20.8/orange!70!black/orange!15} {
            \fill[\cs, rounded corners=3pt] (\xa,0.2) rectangle (\xb,1.75);
            \draw[card, draw=\c] (\xa,0.2) rectangle (\xb,4.5);
            \draw[line width=0.4pt, draw=\c] (\xa,1.75) -- (\xb,1.75);
        }
        \foreach \i/\f in {0/violet!6, 1/violet!6, 2/violet!45, 3/violet!6, 4/violet!6} {
            \draw[line width=0.5pt, draw=violet!70!black, fill=\f, rounded corners=1pt] (0.55,2.46+0.27*\i) rectangle (1.45,2.66+0.27*\i);
        }
        \node[lbl] at (1.0,2.2) {slots $h_j^{t-1}$};
        \node[modV, minimum width=1.6cm, minimum height=1.0cm] (su) at (2.75,3.1) {Slot update\\[-1pt]XAttn, GRU};
        \node[modV, minimum width=1.45cm, minimum height=0.6cm] (ph) at (4.75,3.75) {Pose head};
        \node[modV, minimum width=1.45cm, minimum height=0.6cm] (sh) at (4.75,2.45) {Shape head};
        \node[img] (bel) at (6.55,3.75) {\includegraphics[width=1.3cm]{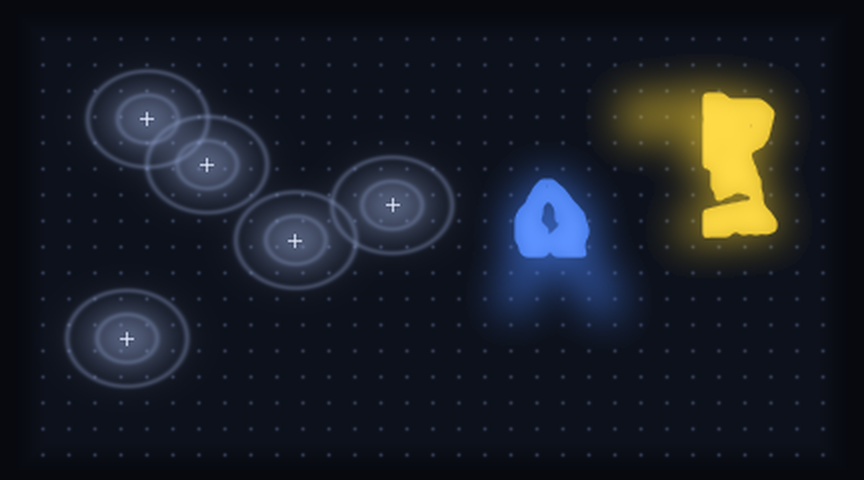}};
        \node[lbl] at (6.55,4.3) {$p(\xi_j \mid h_j^{t})$};
        \draw[line width=0.4pt, gray!60] (5.75,2.15) -- (7.35,2.15);
        \draw[line width=0.7pt, gray!60, domain=5.75:7.35, samples=40, smooth] plot (\x,{2.15+0.26*exp(-((\x-6.55)/0.4)^2)});
        \draw[line width=0.9pt, violet!70!black, domain=5.75:7.35, samples=60, smooth] plot (\x,{2.15+0.7*exp(-((\x-6.68)/0.12)^2)});
        \node[lbl] at (6.5,3.1) {$\mathcal{N}(z_j;\, \bar{z}_j, \Sigma_j)$};
        \node[btl, text=violet!70!black] at (3.95,1.55) {Belief update};
        \node[eqn] at (3.95,1.14) {$h_j^{t} = \mathrm{GRU}\big(h_j^{t-1},\ \mathrm{XAttn}(h_j^{t-1}, [f_t; G_t])\big)$,\ \ $h_j \in \mathbb{R}^{512}$};
        \node[eqn] at (3.95,0.66) {$b_t = \prod_{j=1}^{J} b_t^{j}$,\ \ $b_t^{j} = \mathcal{N}(z_j;\, \bar{z}_j, \Sigma_j)\; p(\xi_j \mid h_j^{t})$};

        \node[chipin] (g) at (10.2,4.2) {Instruction $g$: ``pick up the drill''};
        \node[frz, minimum width=1.2cm, minimum height=0.6cm] (et) at (8.75,3.45) {$E_{\mathrm{text}}$};
        \node[modB, minimum width=1.3cm, minimum height=0.7cm] (rho) at (8.75,2.45) {Projection\\[-1pt]$\rho$};
        \node[op, minimum size=0.62cm, font=\scriptsize] (ip) at (10.05,2.95) {$\langle\cdot,\cdot\rangle$};
        \foreach \i/\h/\c in {0/0.11/{196,74,6}, 1/0.07/{104,204,104}, 2/0.09/{48,212,232}, 3/0.92/{255,214,48}, 4/0.13/{255,188,104}, 5/0.18/{72,132,255}, 6/0.08/{255,112,186}} {
            \definecolor{bc}{RGB}{\c}
            \draw[line width=0.3pt, draw=black!60, fill=bc] (10.62+0.21*\i,2.8) rectangle (10.79+0.21*\i,2.8+\h);
        }
        \draw[line width=0.4pt, gray!70!black] (10.55,2.8) -- (12.15,2.8);
        \node[lbl] at (11.4,2.45) {$p(j^{\star} = j \mid g, b_t)$};
        \node[opbox, minimum width=1.1cm, minimum height=0.7cm] (ent) at (13.2,2.95) {Entropy\\[-1pt]$H_t$};
        \node[blk, font=\tiny\bfseries] (o5) at (12.75,4.2) {5};
        \node[btl, text=blue!55!cyan!80!black] at (11.0,1.55) {Target head and uncertainty};
        \node[eqn] at (11.0,1.14) {$p(j^{\star} = j \mid g, b_t) = \mathrm{softmax}_j\, \langle \rho(\bar{z}_j),\, E_{\mathrm{text}}(g) \rangle$};
        \node[eqn] at (11.0,0.66) {$H_t = H[p(j^{\star} \mid g, b_t)] + \sum_{j} p(j^{\star} = j \mid g, b_t)\, H[b_t^{j}]$};

        \draw[opbox, rounded corners=0pt] (14.6,2.95) -- (15.45,3.55) -- (16.3,2.95) -- (15.45,2.35) -- cycle;
        \node[lbl] at (15.45,2.95) {Stop\\[-1pt]gate};
        \node[modO, minimum width=1.4cm, minimum height=0.9cm] (fm) at (17.45,2.95) {Forward\\[-1pt]model $\hat{f}_{\phi}$};
        \foreach \k/\n/\w/\f in {0/tap/0.35/orange!25, 1/stroke/0.9/orange!85!black, 2/{pinch-slide}/0.6/orange!25} {
            \node[lbl, anchor=east] at (19.72,3.33-0.38*\k) {\n};
            \draw[line width=0.3pt, draw=orange!70!black, fill=\f] (19.8,3.21-0.38*\k) rectangle (19.8+\w,3.45-0.38*\k);
        }
        \node[lbl] at (19.5,3.82) {$\mathrm{IG}_t(c) - \lambda\, \mathrm{cost}_t(c)$};
        \node[btl, text=orange!70!black] at (17.55,1.55) {Active touch};
        \node[eqn] at (17.55,1.2) {$c_{t+1} = \arg\max_{c}\ \mathrm{IG}_t(c) - \lambda\, \mathrm{cost}_t(c)$};
        \node[eqn] at (17.55,0.84) {$\mathrm{IG}_t(c) = \mathbb{E}_{(z,\xi) \sim b_t}\, \mathbb{E}_{(f,G) \sim \hat{f}_{\phi}} \big[ H_t - H_{t+1} \big]$};
        \node[eqn] at (17.55,0.46) {\scalebox{0.9}{$T = \min\{ t : H[b_t^{j^{\star}_t}] \leq \tau,\ p(j^{\star}_t \mid g, b_t) \geq \gamma \} \wedge (T_0 {+} K)$}};

        \draw[flow, draw=violet!70!black] (1.45,3.1) -- (su.west);
        \draw[flow, draw=violet!70!black, rounded corners=2pt] (su.east) -- (3.8,3.1) -- (3.8,3.75) -- (ph.west);
        \draw[flow, draw=violet!70!black, rounded corners=2pt] (su.east) -- (3.8,3.1) -- (3.8,2.45) -- (sh.west);
        \draw[flow, draw=violet!70!black] (ph.east) -- (bel.west);
        \draw[flow, draw=violet!70!black] (sh.east) -- (5.72,2.45);
        \draw[flow, draw=violet!70!black] (7.38,2.45) -- (rho.west) node[lbl, pos=0.5, above, text=black] {$\bar{z}_j$};
        \draw[flow] (g.south -| et.north) -- (et.north);
        \draw[flow] (g.east) -- (o5);
        \draw[flow, draw=blue!55!cyan!80!black, rounded corners=2pt] (et.east) -- (10.05,3.45) -- (ip.north);
        \draw[flow, draw=blue!55!cyan!80!black, rounded corners=2pt] (rho.east) -- (10.05,2.45) -- (ip.south);
        \draw[flow, draw=blue!55!cyan!80!black] (ip.east) -- (10.52,2.95);
        \draw[flow, draw=blue!55!cyan!80!black] (12.18,2.95) -- (ent.west);
        \draw[flow] (ent.east) -- (14.6,2.95);
        \draw[flow, draw=orange!70!black] (16.3,2.95) -- (fm.west) node[lbl, pos=0.5, above, text=black] {no};
        \draw[flow, draw=orange!70!black] (fm.east) -- (18.4,2.95);
        \node[lbl, anchor=west] at (15.55,2.2) {yes};
        \firebadge{su} \firebadge{ph} \firebadge{sh} \firebadge{rho} \firebadge{fm} \snowbadge{et}
      \end{scope}

      \begin{scope}[shift={(0,0)}]
        \draw[frm] (0,0) rectangle (13.4,3.9);
        \node[bt] at (1.7,3.9) {\textcircled{\scriptsize 4}\ Touch-to-Token Renderer};
        \foreach \xa/\xb/\c/\cs in {0.2/7.7/teal!60!black/teal!13, 7.9/13.2/magenta!55!black/magenta!10} {
            \fill[\cs, rounded corners=3pt] (\xa,0.2) rectangle (\xb,1.0);
            \draw[card, draw=\c] (\xa,0.2) rectangle (\xb,3.6);
            \draw[line width=0.4pt, draw=\c] (\xa,1.0) -- (\xb,1.0);
        }
        \node[frz, minimum width=1.3cm, minimum height=0.9cm] (bank) at (1.1,2.7) {Token\\bank};
        \node[img] (pt) at (2.4,2.7) {\includegraphics[width=0.7cm]{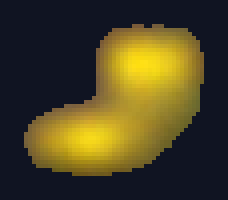}};
        \node[opbox, minimum width=0.9cm, minimum height=0.6cm] (shf) at (3.42,2.7) {Shift};
        \node[img] (shi) at (4.62,2.7) {\includegraphics[width=1.1cm]{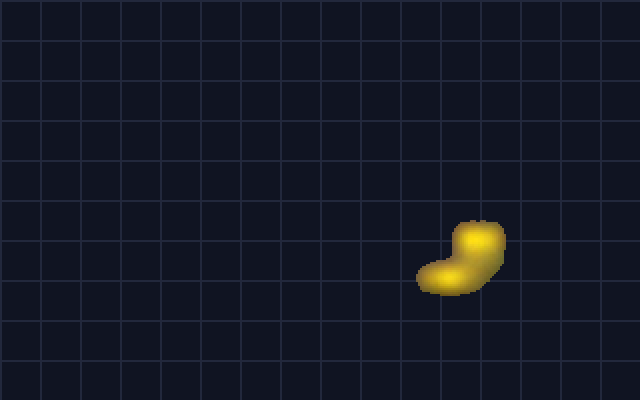}};
        \node[op, minimum size=0.42cm, font=\scriptsize] (pl) at (5.58,2.7) {$+$};
        \node[img] (z0) at (6.68,2.7) {\includegraphics[width=1.2cm]{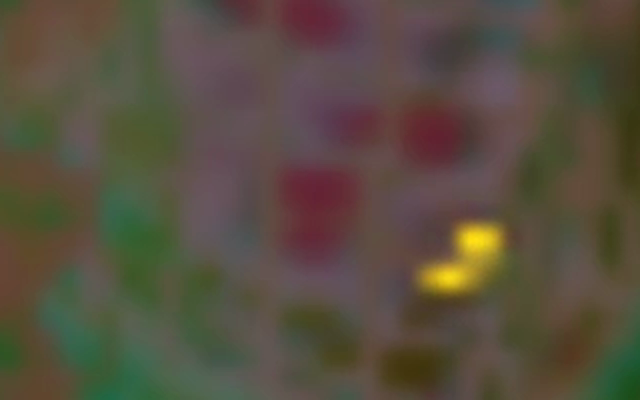}};
        \node[img] (zd) at (5.58,1.5) {\includegraphics[width=1.0cm]{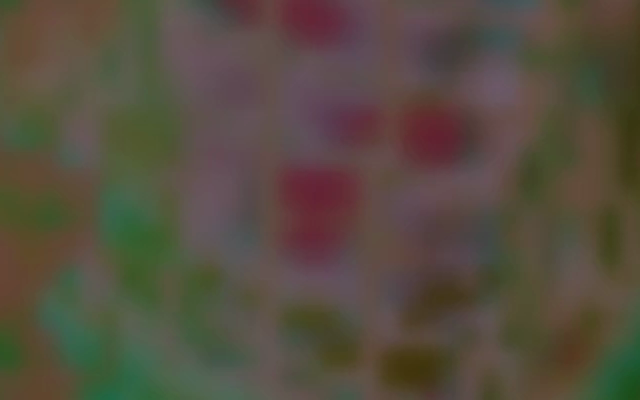}};
        \node[lbl, anchor=east] at (4.98,1.5) {$Z^{\circ} = E_v(I^{\circ})$};
        \node[lbl] at (2.4,3.28) {$B_{k^{\star}}$};
        \node[lbl] at (4.62,3.28) {$\tilde{B}_j$, $M_j$};
        \node[lbl] at (6.68,3.28) {$\hat{Z}_0$};
        \node[btl, text=teal!60!black, anchor=west] at (0.35,0.6) {Composite};
        \node[eqn, anchor=east] at (7.55,0.6) {$\hat{Z}_0 = \sum_{j} M_j \odot \tilde{B}_j + \big(1 - \sum_{j} M_j\big) \odot Z^{\circ}$};

        \node[modM, minimum width=1.6cm, minimum height=0.9cm] (rf) at (9.2,2.7) {Token refiner\\[-1pt]$R_{\psi}$, 4 layers};
        \node[op, minimum size=0.42cm, font=\scriptsize] (ad) at (10.65,2.7) {$+$};
        \node[opbox, minimum width=1.0cm, minimum height=0.6cm] (ln) at (11.75,2.7) {$\mathrm{LN}_{E_v}$};
        \node[chipin] (sl) at (10.55,1.5) {set $\mathcal{S} = \{[\hat{z}_j;\, \mathrm{PE}(\hat{\xi}_j);\, G_j]\}_{j=1}^{J}$};
        \node[btl, text=magenta!55!black, anchor=west] at (8.05,0.6) {Refine};
        \node[eqn, anchor=east] at (13.05,0.6) {$\hat{Z} = \mathrm{LN}_{E_v}\big(\hat{Z}_0 + R_{\psi}(\hat{Z}_0, \mathcal{S})\big)$};

        \draw[flow, draw=teal!60!black] (bank.east) -- (pt.west);
        \draw[flow, draw=teal!60!black] (pt.east) -- (shf.west);
        \draw[flow, draw=teal!60!black] (shf.east) -- (shi.west);
        \draw[flow, draw=teal!60!black] (shi.east) -- (pl.west);
        \draw[flow, draw=teal!60!black] (zd.north) -- (pl.south);
        \draw[flow, draw=teal!60!black] (pl.east) -- (z0.west);
        \draw[flow, draw=magenta!55!black] (z0.east) -- (rf.west);
        \draw[flow, draw=magenta!55!black] (rf.east) -- (ad.west);
        \draw[flow, draw=magenta!55!black, rounded corners=2pt] (8.08,2.7) -- (8.08,3.38) -- (10.65,3.38) -- (ad.north);
        \draw[flow, draw=magenta!55!black] (ad.east) -- (ln.west);
        \draw[flow] (sl.north -| rf.south) -- (rf.south);
        \firebadge{rf} \snowbadge{bank}
        \fill[white] (6.08,1.82) circle [radius=0.15cm]; \pic[scale=0.18] at (6.08,1.82) {snow};
      \end{scope}

      \begin{scope}[shift={(13.6,0)}]
        \draw[frm] (0,0) rectangle (7.4,3.9);
        \node[bt] at (0.25,3.9) {\textcircled{\scriptsize 5}\ Frozen Policy};
        \fill[blue!60!black!9, rounded corners=3pt] (0.2,0.2) rectangle (7.2,1.0);
        \draw[card, draw=blue!60!black] (0.2,0.2) rectangle (7.2,3.6);
        \draw[line width=0.4pt, draw=blue!60!black] (0.2,1.0) -- (7.2,1.0);
        \node[img, draw=white, line width=0.5pt] at (0.78,2.86) {\includegraphics[width=0.95cm]{figures/images/architecture/tok1.png}};
        \node[img, draw=white, line width=0.5pt] at (0.86,2.78) {\includegraphics[width=0.95cm]{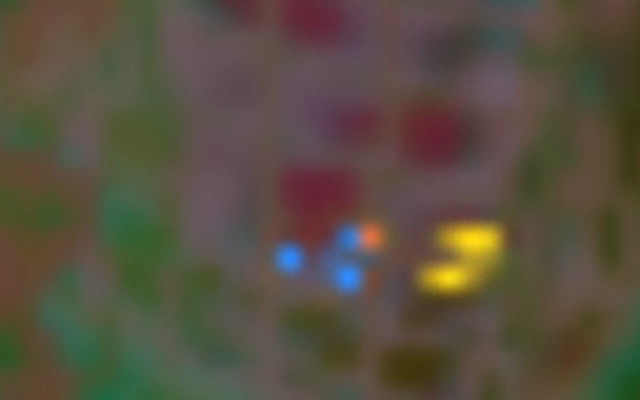}};
        \node[img, draw=white, line width=0.5pt] (zk) at (0.94,2.7) {\includegraphics[width=0.95cm]{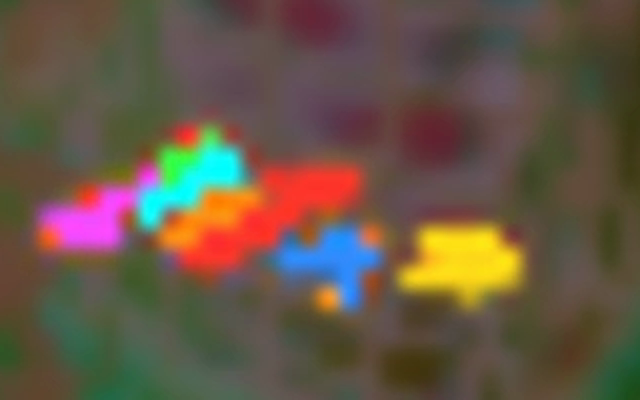}};
        \node[lbl] at (0.86,3.36) {$\hat{Z}_k$};
        \node[frz, minimum width=1.2cm, minimum height=0.8cm] (pr) at (2.4,2.7) {Projector};
        \node[frz, minimum width=1.1cm, minimum height=0.8cm] (ll) at (3.8,2.7) {Llama 2\\7B};
        \node[frz, minimum width=1.1cm, minimum height=0.8cm] (ah) at (5.1,2.7) {Action\\head};
        \node[img, draw=white, line width=0.5pt] at (6.36,2.86) {\includegraphics[width=0.9cm]{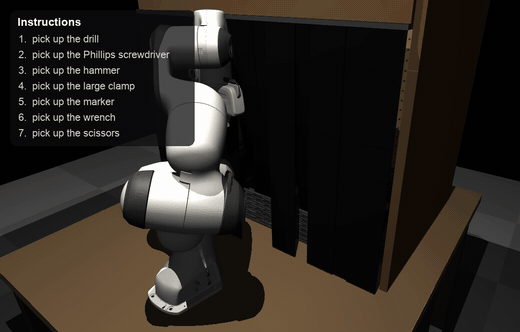}};
        \node[img, draw=white, line width=0.5pt] at (6.44,2.78) {\includegraphics[width=0.9cm]{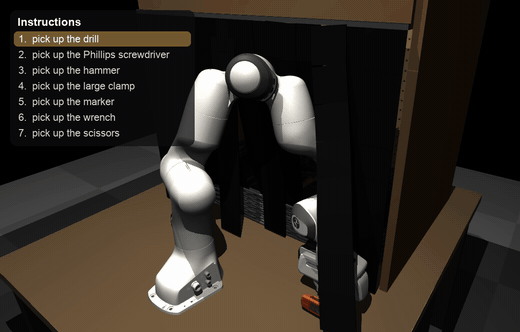}};
        \node[img, draw=white, line width=0.5pt] (ac) at (6.52,2.7) {\includegraphics[width=0.9cm]{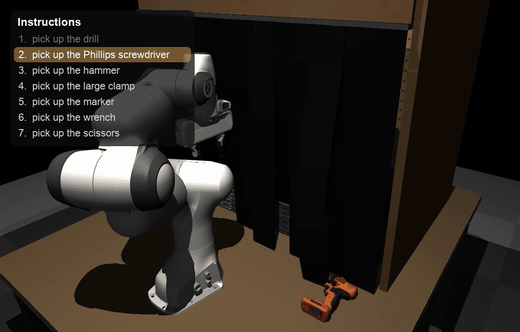}};
        \node[lbl] at (6.44,3.36) {$a_k$};
        \node[chipin] (g5) at (2.75,1.5) {$g$: ``pick up the drill''};
        \node[chipin] (q5) at (4.75,1.5) {$q_k$};
        \node[btl, text=blue!60!black, anchor=west] at (0.35,0.6) {Unchanged weights (A1)};
        \node[eqn, anchor=east] at (7.05,0.6) {$a_k = \pi(\hat{Z}_k, g, q_k)$};
        \draw[flow, draw=blue!60!black] (zk.east) -- (pr.west);
        \draw[flow, draw=blue!60!black] (pr.east) -- (ll.west);
        \draw[flow, draw=blue!60!black] (ll.east) -- (ah.west);
        \draw[flow, draw=blue!60!black] (ah.east) -- (ac.west);
        \draw[flow] (g5.north -| 3.6,0) -- (3.6,2.3);
        \draw[flow, rounded corners=2pt] (q5.north) -- (4.75,2.0) -- (4.0,2.0) -- (4.0,2.3);
        \snowbadge{pr} \snowbadge{ll} \snowbadge{ah}
      \end{scope}

      \draw[wire] (9.3,12.6) -- (10.1,12.6) -- (10.1,18.035) -- (10.8,18.035);
      \node[font=\scriptsize, rotate=90, fill=white, inner sep=1.5pt] at (10.1,15.6) {$o_t$, $u_t$};

      \draw[wire] (0.2,14.975) -- (-0.4,14.975) -- (-0.4,9.85) -- (1.0,9.85) -- (1.0,8.31);
      \node[font=\scriptsize, rotate=90, fill=white, inner sep=1.5pt] at (-0.4,12.4) {$\{C_j\}$, $\mu_j$};

      \draw[line width=0.7pt, draw=green!45!black, rounded corners=3pt] (20.6,13.1) -- (20.82,13.1) -- (20.82,10.7);
      \draw[line width=0.7pt] (20.6,10.7) -- (20.82,10.7);
      \fill (20.82,10.7) circle [radius=0.05cm];
      \draw[wire] (20.82,10.7) -- (20.82,9.6) -- (2.75,9.6) -- (2.75,8.16);
      \node[font=\scriptsize, anchor=west] at (2.82,9.2) {$f_t$, $G_t$};
      \node[font=\scriptsize, anchor=west] at (21.05,12.0) {$G_t$};

      \draw[white, line width=3pt] (19.5,9.47) -- (19.5,9.73);
      \draw[wire, draw=orange!85!black, line width=0.8pt] (19.5,8.6) -- (19.5,9.85) -- (3.9,9.85) -- (3.9,10.5);
      \node[font=\scriptsize, anchor=west, text=orange!85!black] at (19.58,8.82) {$c_{t+1}$};

      \draw[wire] (15.45,6.9) -- (15.45,6.5) -- (14.2,6.5) -- (14.2,4.22) -- (1.1,4.22) -- (1.1,3.16);
      \node[font=\scriptsize, anchor=south, fill=white, inner sep=1pt] at (7.6,4.24) {$(\hat{z}_j, \hat{\xi}_j)$ of every resolved cluster};

      \draw[-{Latex[length=4pt]}, line width=0.7pt, draw=magenta!55!black] (12.25,2.7) -- (13.9,2.7);
      \node[font=\scriptsize, anchor=south] at (12.85,2.72) {$\hat{Z}$};
    \end{tikzpicture}
    }
    \caption{Architecture of \methodAbbr{} for the toolbox scene and the OpenVLA-OFT policy. \textbf{(1)} Clusters are balls around the locations $\mu_j$, whose uncertainty is the standard deviation $\sigma_c$ of the pose prior (A), or connected components (CC) of the contact height $h(x) = z_{\mathrm{contact}}(x)$ above $h_0$ after $T_0$ taps on a lattice $\Lambda$ (B). A tap descends with closed jaws, a stroke slides in the plane with closed jaws, and a pinch-slide closes on the object and slides, each through $F$ waypoints $x_{1:F}$ along $\partial C_j$. A frame holds the images $I^{s}_{f}$, $s \in \{\mathrm{L}, \mathrm{R}, \mathrm{tip}\}$, the pose $p_f$ (position, 6D rotation), the aperture $\delta_f$, and the wrench $w_f$ (Sec.~\ref{sec:method-encoder}). \textbf{(2)} $I_{\mathrm{ref}}$ is the no-contact image, $u_t$ the one-hot primitive, $D^{s}_{f}$ the predicted indentation, $\Pi$ the sensor intrinsics, $H^{s}(p_f)$ the sensor pose, $\mathcal{P}_f$ the back-projected points, and PE encodes position and frame time $\tau_f$. \textbf{(3)} The block implements Eqs.~\eqref{eq:slot} to~\eqref{eq:stop}. The pose prior is $\mathcal{N}(\mu_j, \sigma_c^{2} I)$ or uniform, and a contact whose prediction error exceeds a threshold scales the process noise $Q$ by $\alpha$. $\rho$ is an MLP, $E_{\mathrm{text}}$ a SigLIP text encoder, and $\hat{f}_{\phi}(f, G \mid z, \xi, c)$ scores candidate contacts. Resolved clusters, $H[b_T^{j}] \leq \tau$, pass $\arg\max b_T^{j}$ to (4) (Sec.~\ref{sec:method-wm}). \textbf{(4)} The block implements Eqs.~\eqref{eq:composite} to~\eqref{eq:loss}. The bank holds patch tokens $B_k$, a soft mask, and the shape code $z_k$ for each training object at 24 yaws, and $k^{\star} = \arg\min_k \lVert z_k - \hat{z}_j \rVert$. A refiner layer is a linear map ($2176 \rightarrow 768$), self-attention, cross-attention to $\mathcal{S}$, a feed-forward network, and a zero-initialized linear output (Sec.~\ref{sec:method-renderer}). \textbf{(5)} The projector is an MLP ($2176 \rightarrow 4096$), and Llama 2 7B has 32 layers. The panel shows $\hat{Z}_k$ as a PCA view as contacts accumulate (Sec.~\ref{sec:method-exec}).}
    \label{fig:architecture}
\end{figure*}

%% file: sections/section-4-method.tex
\section{Method}
\label{sec:method}

\subsection{Overview}
\label{sec:method-overview}
To let a frozen policy act on touch, \methodAbbr{} selects informative contacts (Sec.~\ref{sec:method-wm}) and maps their observations into the visual tokens on which the policy trained. The mapping $\Phi$ returns a token map $\hat{Z}_k = \Phi(o_{\leq k}, Z^{\circ}_k, q_{\leq k}) \in \mathbb{R}^{N \times d}$ at every control step $k$, on which the policy acts as $a_k = \pi(\hat{Z}_k, g, q_k)$, where $o_{\leq k}$ denotes the contact observations up to step $k$, $Z^{\circ}_k$ the current vision-denied tokens, and $q_{\leq k}$ the proprioceptive history. Because $\pi$ is fixed, $\hat{Z}_k$ must encode the part of $\sigma$ that the task depends on and lie in or near the visual-token space of $\pi$, so that $\pi$ acts as it does on the full-vision tokens of the same scene state. The mapping has four steps (blocks 1 to 4 of Fig.~\ref{fig:architecture}). It acquires contact observations, encodes each one into a contact feature, fuses the features into a belief over the shape and pose of every object, and renders the belief as a token map $\hat{Z}$ that replaces $E_v(I)$ in the frozen policy (block 5). Two decisions shape this design. First, because a single contact constrains only a patch of one surface, \methodAbbr{} maintains an explicit belief, which accumulates contacts and determines where to touch next and when to stop. Second, because touch measures geometry but not appearance, \methodAbbr{} takes the appearance from stored tokens of training objects and composites them onto the tokens $Z^{\circ}$ of the vision-denied image. The object tokens therefore start from outputs of $E_v$, whereas an image renderer would have to synthesize pixels that $E_v$ then maps to tokens.

\subsection{Touch Acquisition and Tactile Encoder}
\label{sec:method-encoder}
Before the policy acts, the robot explores by touch, starting from one candidate object per cluster $C_j$, $j = 1, \ldots, J$. With the locations $\mu_i$, each defines a cluster, the ball of radius $r$ around it, so $J = M$ and $\mu_j$ is the center of $C_j$. Without them, the robot taps the workspace on a lattice (in experiments, we use a 5\,cm spacing) and takes the connected components of the lattice points above the support surface as clusters. We treat each cluster as one object, which holds for objects farther apart than the lattice spacing. The lattice takes $T_0$ taps, which do not count toward the budget $K$ (A3), and $T_0 = 0$ without it.

To resolve the shape and pose of each cluster, the robot makes contacts $c_t$, $t = T_0 + 1, \ldots, T$ (Sec.~\ref{sec:method-wm}), each one of three primitives, a tap, a stroke, or a pinch-slide along a cluster boundary, and records $o_t = (\mathbf{T}_t, p_t, w_t)$ over $F = 8$ frames, with tactile images from three gel sensors, so that the encoder observes surface shape along a motion. To isolate the contact, the tactile encoder (block 2 of Fig.~\ref{fig:architecture}) embeds the difference between each tactile image and its no-contact reference with a Sparsh backbone~\cite{higuera2024sparsh} and trained low-rank adaptation (LoRA) adapters, and a depth head predicts the gel indentation. To locate that geometry in the workspace, the encoder back-projects the indentation through the known sensor pose into world-frame points, which a PointNet++ network encodes into geometry tokens $G_f$ for each frame $f$, collected as $G_t$. A proprioception token $\eta_f$, embedded from the pose, wrench, aperture, and primitive of the frame, attends to the projected backbone tokens $A_f$ and to $G_f$, which yields a frame feature $e_f$, and a causal transformer over the $F$ frame features outputs the contact feature $f_t \in \mathbb{R}^{256}$. The other components consume only $f_t$ and $G_t$.

\subsection{Tactile World Model and Active Touch}
\label{sec:method-wm}
To fuse the contacts on each object, the tactile world model keeps one slot $h_j \in \mathbb{R}^{512}$ per cluster. When contact $t$ touches cluster $j$, a gated recurrent unit (GRU) updates that slot by cross-attention ($\mathrm{XAttn}$) to the encoded contact,
\begin{equation}
    h_j^{t} = \mathrm{GRU}\big(h_j^{t-1},\ \mathrm{XAttn}(h_j^{t-1}, [f_t; G_t])\big),
    \label{eq:slot}
\end{equation}
and leaves the other slots unchanged. A shape head outputs the mean $\bar{z}_j$ and diagonal covariance $\Sigma_j$ of a Gaussian over a shape code $z_j \in \mathbb{R}^{256}$ in the latent space of a variational autoencoder trained on object meshes. A pose head outputs a categorical distribution over the pose $\xi_j$, which \methodAbbr{} restricts to position and yaw on the support surface, on a $64 \times 64$ grid of positions and 24 yaw bins. The belief factorizes over clusters,
\begin{equation}
    b_t = \prod_{j=1}^{J} b_t^j, \quad b_t^j = \mathcal{N}\big(z_j;\, \bar{z}_j, \Sigma_j\big)\, p\big(\xi_j \mid h_j^{t}\big),
    \label{eq:belief}
\end{equation}
with a Gaussian pose prior of standard deviation $\sigma_c$ centered on $\mu_j$, or a uniform prior without the $\mu_i$. Because a contact can displace an object (A2), the pose distribution diffuses by a process noise $Q$ between contacts, which \methodAbbr{} scales by a factor $\alpha$ after a contact whose prediction error exceeds a threshold.

With an instruction $g$ before exploration, a target head identifies the instructed object by scoring each cluster,
\begin{equation}
    p\big(j^{\star} = j \mid g, b_t\big) = \mathrm{softmax}_j\, \big\langle \rho(\bar{z}_j),\, E_{\mathrm{text}}(g) \big\rangle,
    \label{eq:target}
\end{equation}
where $\rho$ is a trained projection and $E_{\mathrm{text}}$ is the frozen SigLIP text encoder~\cite{zhai2023siglip}. The task-relevant uncertainty then combines the entropy of the target index with the expected entropy of the shape and pose of the target,
\begin{equation}
    H_t = H\big[p(j^{\star} \mid g, b_t)\big] + \sum_{j=1}^{J} p\big(j^{\star} = j \mid g, b_t\big)\, H\big[b_t^j\big],
    \label{eq:entropy}
\end{equation}
where $H[b_t^j]$ adds the entropy of the pose distribution and the differential entropy of the shape Gaussian. Without an instruction, $H_t = \sum_j H[b_t^j]$. To choose the next contact, a learned forward model $\hat{f}_{\phi}$ predicts the encoder output of a candidate contact $c$ for a shape and pose sampled from the belief, and \methodAbbr{} takes the candidate primitive and boundary location that maximizes the expected entropy reduction minus a motion cost,
\begin{align}
    c_{t+1} &= \arg\max_{c}\ \mathrm{IG}_t(c) - \lambda\, \mathrm{cost}_t(c), \label{eq:eig} \\
    \mathrm{IG}_t(c) &= \mathbb{E}_{(z, \xi) \sim b_t}\, \mathbb{E}_{(f, G) \sim \hat{f}_{\phi}(\cdot \mid z, \xi, c)} \big[ H_t - H_{t+1} \big], \nonumber
\end{align}
where $H_{t+1}$ follows from Eq.~\eqref{eq:slot} applied to the predicted output and $\mathrm{cost}_t(c)$ is the end-effector travel to $c$. Exploration stops when the belief resolves the most probable target $j^{\star}_t$ and the target head identifies it, or when the contacts exhaust the budget $K$ (A3),
\begin{equation}
    T = \min\Big\{\, t : H\big[b_t^{j^{\star}_t}\big] \leq \tau,\ \ p\big(j^{\star}_t \mid g, b_t\big) \geq \gamma \,\Big\} \wedge (T_0 + K),
    \label{eq:stop}
\end{equation}
where $\wedge$ denotes the minimum. Without an instruction, it stops when $H[b_t^j] \leq \tau$ for every cluster. The renderer receives the most probable shape code and pose, $(\hat{z}_j, \hat{\xi}_j)$, of every resolved cluster, that is, of every cluster with $H[b_T^j] \leq \tau$.

\subsection{Touch-to-Token Renderer}
\label{sec:method-renderer}
The renderer maps the estimates to a token map on the grid of $E_v$ in two steps.

\paragraph{Composite}
To supply object tokens that $E_v$ itself produced, the renderer retrieves them from a token bank. Before deployment, we render each object of $\mathcal{O}_{\mathrm{train}}$ alone at 24 yaws from the camera of $\pi$ against the background of a vision-denied scene, pass each view through $E_v$, and store the tokens of the patches that the object covers, the covered fraction of each patch as a soft mask, and the shape code. At test time, the renderer retrieves for each resolved cluster the entry whose shape code is nearest to $\hat{z}_j$ at the yaw bin of $\hat{\xi}_j$. It shifts the retrieved tokens $\tilde{B}_j$ and mask $M_j$ on the grid to the image position of $\hat{\xi}_j$, which follows from the camera calibration (A6), and composites them onto the vision-denied tokens,
\begin{equation}
    \hat{Z}_0 = \sum_{j=1}^{J} M_j \odot \tilde{B}_j + \Big(1 - \sum_{j=1}^{J} M_j\Big) \odot Z^{\circ},
    \label{eq:composite}
\end{equation}
where $\odot$ multiplies each token by its mask value and the sums run over the resolved clusters. At a token that several masks cover, the renderer keeps only the mask of the object nearest to the camera, so that the masks sum to at most one. The composite represents the vision-denied scene with the objects placed at their estimated image positions. Because the retrieval key is the shape code, a held-out instance appears as its nearest training shape, with the appearance of that training object.

\paragraph{Refine}
A grid shift neglects perspective, the offset of an object within a patch, and the effect of an object on the surrounding tokens through the layers of $E_v$. To correct these errors, a four-layer transformer refiner $R_{\psi}$ attends over all tokens of $\hat{Z}_0$ and over a conditioning set $\mathcal{S} = \{[\hat{z}_j; \mathrm{PE}(\hat{\xi}_j); G_j]\}_{j=1}^{J}$ with one entry per resolved cluster, and it outputs a zero-initialized residual,
\begin{equation}
    \hat{Z} = \mathrm{LN}_{E_v}\big(\hat{Z}_0 + R_{\psi}(\hat{Z}_0, \mathcal{S})\big),
    \label{eq:refine}
\end{equation}
where $\mathrm{PE}$ is a positional encoding, $G_j$ collects the geometry tokens of the contacts on cluster $j$, and $\mathrm{LN}_{E_v}$ is a layer normalization whose affine parameters are fixed to the channel statistics of $E_v$, applied separately to each backbone when $E_v$ concatenates two. The refiner can change every token and starts from the composite. Only the token bank and the refiner are specific to a policy. The bank depends on $E_v$ and on the camera view, and the refiner also depends on $\pi$ through its training loss (Sec.~\ref{sec:method-training}), so adapting \methodAbbr{} to another policy requires rebuilding the bank and retraining the refiner.

\subsection{Execution and Training}
\label{sec:method-exec}
\label{sec:method-training}
At each control step, $\hat{Z}$ replaces the output of $E_v$ as Sec.~\ref{sec:problem} defines it, which is the projector input for a VLA, the tokenizer latent for a world-action model, the final feature map for a convolutional encoder, and the patch tokens for a vision transformer. The layers that follow, such as a pooling layer or a latent-state model, run unchanged. For a planner that requires a goal observation, the renderer produces the goal token map from the same shape estimates placed at the goal pose. In this paper, the object estimates remain fixed once exploration stops. At every control step $k$, the renderer composites the same object tokens onto the current vision-denied tokens $Z^{\circ}_k$, so the part of the scene that the camera observes, including the robot arm, remains current in $\hat{Z}_k$, whereas the objects remain at their estimated poses (Sec.~\ref{sec:limitations}). For a policy with a wrist camera, \methodAbbr{} renders the fixed cameras and passes the vision-denied wrist tokens unchanged. Without an instruction before exploration, $\hat{Z}$ does not depend on $g$, and one exploration serves every instruction. Force limits and a retract-and-retry rule guard execution against objects that the belief did not capture.

All trained components learn from task-agnostic data (A5). Contact observations on $\mathcal{O}_{\mathrm{train}}$ at known shape and pose supervise the tactile encoder, the shape and pose heads, and the forward model. We sample these contacts at random over the three primitives and over the cluster boundary, with the stop rule disabled, because the forward model must be accurate for every candidate that Eq.~\eqref{eq:eig} scores and not only for the selected ones. A contrastive loss aligns the projected shape code of each training object with the text embedding of its category name to train the target head. The refiner trains on composites $\hat{Z}_0$ that the renderer builds from the estimates of the belief at the end of exploration, so that it trains on the estimation error that it must correct at test time, against the tokens $Z_S = E_v(I_S)$ of the same scene rendered with the objects visible,
\begin{align}
    \mathcal{L} ={}& \big\lVert \hat{Z} - Z_S \big\rVert_2^2 + \beta_1 \sum_{n=1}^{N} \Big( 1 - \cos\big(\hat{Z}_n, Z_{S,n}\big) \Big) \nonumber \\
    & + \beta_2\, \big\lVert \pi(\hat{Z}, g, q) - \pi(Z_S, g, q) \big\rVert_2^2,
    \label{eq:loss}
\end{align}
where $n$ indexes tokens and $g$ ranges over task specifications that $\pi$ accepts. The third term matches the outputs of the frozen policy on the two token maps, so that the loss penalizes differences in the actions of $\pi$ and not only token distance, and its gradient passes through $\pi$ without updating it (A1). The shape autoencoder trains on the meshes of $\mathcal{O}_{\mathrm{train}}$ and then remains frozen, and no component uses a task demonstration.

%% file: sections/section-5-experiments.tex
\section{Experiments}
\label{sec:experiments}

\methodAbbr{} rests on three hypotheses, which we test in simulation. For each one, we state the result that supports it and the insight that a negative result would give.
\begin{itemize}
    \item[\textbf{H1}] \emph{Token-space sufficiency.} A frozen policy $\pi$ completes its task from a token map $\hat{Z}$ that $E_v$ did not produce, when the renderer builds $\hat{Z}$ from stored outputs of $E_v$ at the estimated shapes and poses. A result supports H1 if the task-averaged success rate $S$ with \methodAbbr{} exceeds the vision-denied rate $S^{\circ}$ by more than the standard error, and the recovered fraction $S / S^{\star}$ of the full-vision rate measures its extent. If $S$ remains near $S^{\circ}$ although the estimated shapes and poses are accurate, this indicates that the rendered tokens lack properties of $E_v(I)$ on which $\pi$ depends.
    \item[\textbf{H2}] \emph{Independence of the policy class.} The sufficiency in H1 does not depend on how a policy consumes the output of $E_v$. A result supports H2 if it supports H1 in every policy class, and a class in which it does not indicates a way of consuming $E_v(I)$ that does not admit substituted tokens.
    \item[\textbf{H3}] \emph{Transfer of shape inference.} A belief over a latent shape space learned from $\mathcal{O}_{\mathrm{train}}$ places a held-out instance close enough to a training shape of its category that the tokens of that shape suffice for $\pi$. A result supports H3 to the extent that the retrieval count on held-out instances approaches that on members of $\mathcal{O}_{\mathrm{train}}$. If retrieval succeeds on the latter and fails on the former, the error of the estimated shape and pose indicates whether the shape space does not cover the held-out instance or the stored tokens do not suffice.
\end{itemize}
H1 and H2 concern 21 frozen policies from five classes on 48 benchmark tasks (Tables~\ref{tab:vla} to~\ref{tab:planner}), and H3 concerns four vision-denied retrieval scenes with 13 baselines, on training objects and on held-out instances (Table~\ref{tab:results}). All results are preliminary, and we report no ablations.

\input{tables/simulation_vla}
\input{tables/simulation_wam}
\input{tables/simulation_imitation}
\input{tables/simulation_rl}
\input{tables/simulation_planner}

\subsection{Setup}
\label{sec:exp-setup}

\paragraph{Policies and benchmarks}
We evaluate 21 frozen policies in five classes (Tables~\ref{tab:vla} to~\ref{tab:planner}), each from a checkpoint trained with full vision. The VLA class contains OpenVLA-OFT, $\pi_0$, $\pi_{0.5}$, SmolVLA, and GR00T N1.7, a checkpoint of the GR00T N1 family, on the four LIBERO suites~\cite{liu2023libero} of 10 tasks each. The world-action class runs on LIBERO-Long and on four RoboCasa~\cite{nasiriany2024robocasa} tasks that move an object from the cabinet, sink, microwave, or stove to the counter, and the imitation class on the same four RoboCasa tasks. The reinforcement learning (RL) class and the class of latent world models with planners run on four Meta-World~\cite{yu2019metaworld} tasks, namely pick-out-of-hole, bin-picking, shelf-place, and pick-place. The specification $g$ is a language instruction for the VLA and world-action classes, the fixed task for the imitation and RL classes, and a goal observation for the planner class.

\paragraph{Conditions}
Each policy runs under three conditions. With full vision, it receives its camera images. Under vision denial, the simulator excludes the task-relevant objects from every rendered camera image while they remain physically present, which satisfies the condition of Sec.~\ref{sec:problem}, whereas a physical occluder would also change the image around the objects. Under vision denial with \methodAbbr{}, the robot first explores by touch, and $\hat{Z}$ then replaces $E_v(I^{\circ})$ as Sec.~\ref{sec:method-exec} describes. In the benchmark runs, we take the $\mu_i$ from the simulator state with Gaussian noise of standard deviation $\sigma_c$, which shortens exploration. Only the retrieval scenes also test exploration from the tap lattice. The VLA and world-action classes receive the instruction before exploration, whereas the other classes take no language instruction, so \methodAbbr{} resolves every object for them. We build one token bank and train one refiner per policy, and we train the tactile encoder, the tactile world model, the forward model, the target head, and the shape autoencoder once for all policies. Training a refiner takes about 1 to 5 hours for the smaller policies and 10 to 12 hours for the larger ones. The budget is $K = 50$ contacts in every experiment, and we set $\gamma = 0.9$, $\lambda = 0.1$, $\alpha = 4$, $\beta_1 = 1$, and $\beta_2 = 0.5$. Exploration stops on the entropy rule of Eq.~\eqref{eq:stop} in 65\% of episodes, after 18 contacts on average, and exhausts the budget in the remainder.

\paragraph{Trials}
We run 50 episodes per task and seed, with one seed for the VLA models, which have a single released checkpoint each, three for the world-action, imitation, and planner classes, and five for the RL class. We report the mean success rate with its standard error over seeds, or over the 500 episodes of a suite for the VLA models. Tables~\ref{tab:vla} to~\ref{tab:planner} list every task, and the success rates and recovered fractions that we quote for a policy are averages over its tasks.

\paragraph{Retrieval scenes and baselines}
Four scenes hide the objects behind a physical occluder (Fig.~\ref{fig:scenes}). A toolbox stands behind a curtain, a drawer holds a pile of objects, the target stands in the second row of a pantry shelf, and opaque water fills a sink. The training objects come from the YCB object set~\cite{calli2015ycb}, and 10 held-out instances of the same categories are absent from every training source. Each method must retrieve a named object in 10 trials per scene and object set, with the locations $\mu_i$. We also run \methodAbbr{} without them, in which case it forms its clusters from the tap lattice of Sec.~\ref{sec:method-encoder}. The lattice takes about 97, 126, 60, and 105 taps on average in the toolbox, drawer, pantry, and sink scenes, in addition to the budget $K$. The 13 baselines form three groups (Table~\ref{tab:results}). The first group receives the camera image, either alone or with touch synthesized from it. The second receives the camera image and measured touch. The third receives touch, and FingerSLAM additionally runs with its camera input under vision denial. The base policy is OpenVLA-OFT with frozen weights. As a reference, we run it unmodified, that is, with its vision-denied camera images and without touch. \methodAbbr{} supplies rendered tokens to this same policy, and UniTouch also acts through it, whereas the learned visuo-tactile and vision-to-touch baselines act through their own policies fine-tuned on the training objects, and the perception baselines pass their pose estimate to a scripted grasp. Every baseline has the same access to the training objects as \methodAbbr{}, including their meshes where a method requires them.

\input{figures/scenes}
\input{tables/simulation_results}
\input{figures/exploration}

\subsection{Results}
\label{sec:exp-classes}

\paragraph{H1: rendered tokens recover part of the full-vision success}
Under vision denial, the five VLA models fall to between 0.2\% and 1.1\% success on LIBERO, which is consistent with tokens that carry no information about the objects. With \methodAbbr{}, the same frozen weights reach between 51.0\% and 66.3\%, which is 58\% to 68\% of their full-vision success rate and is consistent with H1. The recovered fraction depends on the suite. For OpenVLA-OFT it is 83\% on LIBERO-Spatial and 78\% on LIBERO-Goal, but 59\% on LIBERO-Object and 53\% on LIBERO-Long, and every VLA model recovers the smallest fraction on one of the latter two suites. We have two candidate explanations, neither of which we have tested. LIBERO-Object asks for one of several grocery items that share a shape, such as two cans or three boxes, and that differ mainly in their printed labels, which contact does not sense. A rendered object could therefore carry the appearance of another item of the same shape, and such items would also split the target probability of Eq.~\eqref{eq:target}, so that exploration runs to the budget instead of stopping early. For LIBERO-Long, the candidate explanation is that the rendered object tokens remain at their estimated poses during execution and therefore do not show the objects that the policy has already moved (Sec.~\ref{sec:limitations}).

\paragraph{H2: every class exceeds its vision-denied rate}
Vision denial reduces all 21 policies to between 0.2\% and 2.8\% success, and with \methodAbbr{} each policy recovers between 47\% and 70\% of its full-vision success rate, with a mean of 59\%. For every policy, $S$ exceeds $S^{\circ}$ by more than the standard error, which is consistent with H2. The recovered fraction lies between 58\% and 68\% for the VLA class, 54\% and 61\% for the world-action class, 53\% and 59\% for the imitation class, 55\% and 70\% for the RL class, and 47\% and 60\% for the planner class. It varies less across policies than the absolute success rate, which ranges from 4.0\% for Diffusion Policy to 66.3\% for OpenVLA-OFT and follows the full-vision success rate of each policy. Three caveats apply. Each class runs on its own benchmark, so this comparison does not separate the policy class from the benchmark. The imitation policies succeed in at most 24.0\% of episodes with full vision, so their recovered fractions rest on low absolute rates. The recovered fractions of the imitation and RL policies carry standard errors of 10 to 19 points, so the differences between these classes lie within the standard error, and the standard errors of the RL policies reach 16 points on a single task, so their per-task differences are imprecise.

\paragraph{H3: retrieval partly transfers to held-out instances}
\label{sec:exp-scenes}
On training objects, \methodAbbr{} retrieves the named object in 35 of 40 trials and retrieves another object in 3. The strongest baseline, FingerSLAM, reaches 21 of 40, and no other baseline exceeds 16. Fig.~\ref{fig:exploration} shows the rendered tokens of one episode per scene as contacts accumulate. On held-out instances, \methodAbbr{} reaches 25 of 40, with 7, 3, 7, and 8 of 10 in the toolbox, drawer, pantry, and sink scenes, whereas FingerSLAM reaches 8 of 40 and no other baseline exceeds 6. The drawer scene, in which the objects lie in a pile, gives the lowest count for \methodAbbr{} on both object sets, with 7 of 10 on training objects and 3 of 10 on held-out instances. A candidate explanation, which we have not tested, is that \methodAbbr{} treats each cluster as one object and therefore merges objects that are in contact (Sec.~\ref{sec:limitations}). Without the $\mu_i$, \methodAbbr{} reaches 34 of 40 on training objects and 27 of 40 on held-out instances, which is within two retrievals of its result with them on both sets. The drawer scene decreases further, to 4 and 2 of 10, which is consistent with connected components that merge the objects of a pile, whereas the other three scenes reach at least 7 of 10. On training objects, wrong retrievals are most frequent for MidasTouch and $\mathcal{N}_0$-VTLA, with 12 and 10 of 40 trials. With 25 held-out against 35 training retrievals, these results support H3 in part, with two qualifications. Each cell rests on 10 trials per scene, so we draw no conclusion about the size of any difference, and every baseline receives the object locations, so the comparison tests shape and pose inference and token rendering rather than search over the workspace.

%% file: tables/simulation_vla.tex
\begin{table}[t]
    \centering
    \footnotesize
    \setlength{\tabcolsep}{1.5pt}
    \caption{Success rate (\%) of VLA models on LIBERO, with 1 seed and 50 episodes per task (10 tasks per suite)}
    \label{tab:vla}
    \begin{tabular*}{\linewidth}{@{\extracolsep{\fill}}ll*{4}{c}@{}}
        \toprule
        Policy & Vision & Spatial & Object & Goal & Long \\
        \midrule
        OpenVLA-OFT & Full & 97.6{\tiny$\pm$0.7} & 98.4{\tiny$\pm$0.6} & 98.0{\tiny$\pm$0.6} & 94.4{\tiny$\pm$1.0} \\
        \cite{kim2025oft} & Denied & 0.8{\tiny$\pm$0.4} & 0.2{\tiny$\pm$0.2} & 2.2{\tiny$\pm$0.7} & 0.0{\tiny$\pm$0.0} \\
         & +\,\methodAbbr{} & 81.4{\tiny$\pm$1.7} & 57.8{\tiny$\pm$2.2} & 76.2{\tiny$\pm$1.9} & 49.6{\tiny$\pm$2.2} \\
        \midrule
        $\pi_0$ & Full & 96.8{\tiny$\pm$0.8} & 98.8{\tiny$\pm$0.5} & 95.8{\tiny$\pm$0.9} & 85.2{\tiny$\pm$1.6} \\
        \cite{black2024pi0} & Denied & 1.2{\tiny$\pm$0.5} & 0.6{\tiny$\pm$0.3} & 0.4{\tiny$\pm$0.3} & 0.0{\tiny$\pm$0.0} \\
         & +\,\methodAbbr{} & 73.6{\tiny$\pm$2.0} & 51.2{\tiny$\pm$2.2} & 70.8{\tiny$\pm$2.0} & 38.4{\tiny$\pm$2.2} \\
        \midrule
        $\pi_{0.5}$ & Full & 98.8{\tiny$\pm$0.5} & 98.2{\tiny$\pm$0.6} & 98.0{\tiny$\pm$0.6} & 92.4{\tiny$\pm$1.2} \\
        \cite{black2025pi05} & Denied & 0.2{\tiny$\pm$0.2} & 1.4{\tiny$\pm$0.5} & 1.8{\tiny$\pm$0.6} & 0.4{\tiny$\pm$0.3} \\
         & +\,\methodAbbr{} & 78.0{\tiny$\pm$1.9} & 60.4{\tiny$\pm$2.2} & 79.4{\tiny$\pm$1.8} & 46.2{\tiny$\pm$2.2} \\
        \midrule
        GR00T N1.7 & Full & 97.6{\tiny$\pm$0.7} & 98.4{\tiny$\pm$0.6} & 97.4{\tiny$\pm$0.7} & 94.6{\tiny$\pm$1.0} \\
        \cite{nvidia2025groot} & Denied & 0.0{\tiny$\pm$0.0} & 1.6{\tiny$\pm$0.6} & 2.8{\tiny$\pm$0.7} & 0.0{\tiny$\pm$0.0} \\
         & +\,\methodAbbr{} & 83.8{\tiny$\pm$1.6} & 48.6{\tiny$\pm$2.2} & 72.4{\tiny$\pm$2.0} & 51.8{\tiny$\pm$2.2} \\
        \midrule
        SmolVLA & Full & 90.2{\tiny$\pm$1.3} & 96.6{\tiny$\pm$0.8} & 92.0{\tiny$\pm$1.2} & 71.2{\tiny$\pm$2.0} \\
        \cite{shukor2025smolvla} & Denied & 0.4{\tiny$\pm$0.3} & 0.2{\tiny$\pm$0.2} & 0.0{\tiny$\pm$0.0} & 0.0{\tiny$\pm$0.0} \\
         & +\,\methodAbbr{} & 64.2{\tiny$\pm$2.1} & 45.4{\tiny$\pm$2.2} & 66.8{\tiny$\pm$2.1} & 27.6{\tiny$\pm$2.0} \\
        \bottomrule
    \end{tabular*}

    \vspace{2pt}
    \parbox{\linewidth}{Vision is full, denied, or denied with \methodAbbr{} (+\,\methodAbbr{}). Values are mean\,$\pm$\,standard error, over the 500 episodes of a suite here and over seeds in Tables~\ref{tab:wam} to~\ref{tab:planner}.}
\end{table}

%% file: tables/simulation_wam.tex
\begin{table}[t]
    \centering
    \footnotesize
    \setlength{\tabcolsep}{1.5pt}
    \caption{Success rate (\%) of world-action models on LIBERO-Long (10 tasks) and on four RoboCasa tasks that move an object to the counter, with 3 seeds and 50 episodes per task and seed}
    \label{tab:wam}
    \begin{tabular*}{\linewidth}{@{\extracolsep{\fill}}ll*{5}{c}@{}}
        \toprule
        Policy & Vision & \shortstack{LIBERO\\Long} & Cabinet & Sink & \shortstack{Micro-\\wave} & Stove \\
        \midrule
        Cosmos Policy & Full & 97.6{\tiny$\pm$0.4} & {52.7{\tiny$\pm$3.3}} & 54.7{\tiny$\pm$5.8} & 45.3{\tiny$\pm$2.4} & {62.7{\tiny$\pm$4.8}} \\
        \cite{kim2026cosmospolicy} & Denied & 0.3{\tiny$\pm$0.1} & 0.0{\tiny$\pm$0.0} & 0.7{\tiny$\pm$0.7} & 0.0{\tiny$\pm$0.0} & 2.0{\tiny$\pm$1.2} \\
         & +\,\methodAbbr{} & 47.3{\tiny$\pm$1.5} & 34.7{\tiny$\pm$3.7} & 37.3{\tiny$\pm$1.8} & 26.0{\tiny$\pm$4.6} & 46.7{\tiny$\pm$2.9} \\
        \midrule
        UVA & Full & 90.0{\tiny$\pm$1.2} & {33.3{\tiny$\pm$6.4}} & 42.7{\tiny$\pm$1.8} & 29.3{\tiny$\pm$4.4} & 36.7{\tiny$\pm$3.5} \\
        \cite{li2025uva} & Denied & 0.0{\tiny$\pm$0.0} & 1.3{\tiny$\pm$0.7} & 0.0{\tiny$\pm$0.0} & 0.0{\tiny$\pm$0.0} & 0.0{\tiny$\pm$0.0} \\
         & +\,\methodAbbr{} & 36.9{\tiny$\pm$1.9} & 20.7{\tiny$\pm$5.3} & 24.0{\tiny$\pm$2.3} & 19.3{\tiny$\pm$1.3} & 25.3{\tiny$\pm$4.1} \\
        \midrule
        UWM & Full & 86.5{\tiny$\pm$1.9} & 44.7{\tiny$\pm$2.7} & {59.3{\tiny$\pm$4.1}} & 38.7{\tiny$\pm$7.1} & {50.7{\tiny$\pm$1.8}} \\
        \cite{zhu2025uwm} & Denied & 0.1{\tiny$\pm$0.1} & 0.0{\tiny$\pm$0.0} & 2.7{\tiny$\pm$1.3} & 0.7{\tiny$\pm$0.7} & 0.0{\tiny$\pm$0.0} \\
         & +\,\methodAbbr{} & 39.4{\tiny$\pm$1.1} & 30.7{\tiny$\pm$2.4} & 40.7{\tiny$\pm$5.9} & 21.3{\tiny$\pm$3.5} & 36.0{\tiny$\pm$2.0} \\
        \midrule
        DreamZero & Full & 83.8{\tiny$\pm$2.3} & 47.3{\tiny$\pm$5.3} & 46.7{\tiny$\pm$3.3} & 26.7{\tiny$\pm$1.8} & 54.0{\tiny$\pm$6.4} \\
        \cite{ye2026dreamzero} & Denied & 0.5{\tiny$\pm$0.1} & 0.0{\tiny$\pm$0.0} & 1.3{\tiny$\pm$1.3} & 0.0{\tiny$\pm$0.0} & 2.0{\tiny$\pm$0.0} \\
         & +\,\methodAbbr{} & 35.8{\tiny$\pm$2.6} & 31.3{\tiny$\pm$4.4} & 32.7{\tiny$\pm$3.3} & 16.0{\tiny$\pm$3.1} & 36.7{\tiny$\pm$5.8} \\
        \bottomrule
    \end{tabular*}
\end{table}

%% file: tables/simulation_imitation.tex
\begin{table}[t]
    \centering
    \footnotesize
    \setlength{\tabcolsep}{1.5pt}
    \caption{Success rate (\%) of imitation policies on the RoboCasa tasks of Table~\ref{tab:wam}, with 3 seeds and 50 episodes per task and seed}
    \label{tab:imitation}
    \begin{tabular*}{\linewidth}{@{\extracolsep{\fill}}ll*{4}{c}@{}}
        \toprule
        Policy & Vision & Cabinet & Sink & Microwave & Stove \\
        \midrule
        Diffusion Policy & Full & 8.7{\tiny$\pm$2.9} & 12.7{\tiny$\pm$4.8} & 2.7{\tiny$\pm$1.8} & 6.0{\tiny$\pm$1.2} \\
        \cite{chi2023diffusion} & Denied & 1.3{\tiny$\pm$0.7} & 0.0{\tiny$\pm$0.0} & 0.0{\tiny$\pm$0.0} & 2.0{\tiny$\pm$1.2} \\
         & +\,\methodAbbr{} & 4.7{\tiny$\pm$1.8} & 7.3{\tiny$\pm$3.3} & 1.3{\tiny$\pm$0.7} & 2.7{\tiny$\pm$2.7} \\
        \midrule
        ACT & Full & 10.0{\tiny$\pm$1.2} & 24.7{\tiny$\pm$5.2} & 6.7{\tiny$\pm$3.5} & 13.3{\tiny$\pm$1.8} \\
        \cite{zhao2023act} & Denied & 0.0{\tiny$\pm$0.0} & 2.7{\tiny$\pm$1.3} & 0.0{\tiny$\pm$0.0} & 2.7{\tiny$\pm$1.3} \\
         & +\,\methodAbbr{} & 5.3{\tiny$\pm$2.4} & 15.3{\tiny$\pm$4.4} & 3.3{\tiny$\pm$1.8} & 6.0{\tiny$\pm$3.1} \\
        \midrule
        BC-Transformer & Full & 18.0{\tiny$\pm$5.3} & 42.0{\tiny$\pm$7.0} & 8.0{\tiny$\pm$4.0} & 28.0{\tiny$\pm$6.4} \\
        \cite{mandlekar2021robomimic} & Denied & 2.7{\tiny$\pm$0.7} & 4.0{\tiny$\pm$1.2} & 1.3{\tiny$\pm$0.7} & 1.3{\tiny$\pm$0.7} \\
         & +\,\methodAbbr{} & 11.3{\tiny$\pm$4.1} & 22.7{\tiny$\pm$5.2} & 4.0{\tiny$\pm$2.0} & 18.7{\tiny$\pm$2.4} \\
        \midrule
        VQ-BeT & Full & 12.7{\tiny$\pm$4.4} & 20.0{\tiny$\pm$2.0} & 6.0{\tiny$\pm$1.2} & 22.0{\tiny$\pm$3.1} \\
        \cite{lee2024vqbet} & Denied & 2.0{\tiny$\pm$1.2} & 0.0{\tiny$\pm$0.0} & 0.7{\tiny$\pm$0.7} & 4.0{\tiny$\pm$1.2} \\
         & +\,\methodAbbr{} & 8.0{\tiny$\pm$1.2} & 10.7{\tiny$\pm$3.5} & 2.0{\tiny$\pm$1.2} & 12.0{\tiny$\pm$4.2} \\
        \bottomrule
    \end{tabular*}
\end{table}

%% file: tables/simulation_rl.tex
\begin{table}[t]
    \centering
    \footnotesize
    \setlength{\tabcolsep}{1.5pt}
    \caption{Success rate (\%) of RL policies on Meta-World, with 5 seeds and 50 episodes per task and seed}
    \label{tab:rl}
    \begin{tabular*}{\linewidth}{@{\extracolsep{\fill}}ll*{4}{c}@{}}
        \toprule
        Policy & Vision & \shortstack{Pick-out-\\of-hole} & \shortstack{Bin-\\picking} & \shortstack{Shelf-\\place} & \shortstack{Pick-\\place} \\
        \midrule
        PPO + VC-1 & Full & 38.4{\tiny$\pm$12.7} & 61.2{\tiny$\pm$8.3} & 14.8{\tiny$\pm$6.1} & 42.0{\tiny$\pm$15.4} \\
        \cite{majumdar2023vc1} & Denied & 0.4{\tiny$\pm$0.4} & 2.8{\tiny$\pm$1.0} & 0.0{\tiny$\pm$0.0} & 1.6{\tiny$\pm$0.7} \\
         & +\,\methodAbbr{} & 21.2{\tiny$\pm$8.1} & 42.8{\tiny$\pm$10.6} & 10.8{\tiny$\pm$3.2} & 32.0{\tiny$\pm$11.9} \\
        \midrule
        PPO + DINOv2 & Full & 45.6{\tiny$\pm$9.8} & 54.4{\tiny$\pm$13.6} & 9.2{\tiny$\pm$4.5} & 50.8{\tiny$\pm$11.2} \\
        \cite{oquab2024dinov2} & Denied & 1.6{\tiny$\pm$1.2} & 2.0{\tiny$\pm$0.6} & 0.4{\tiny$\pm$0.4} & 0.0{\tiny$\pm$0.0} \\
         & +\,\methodAbbr{} & 27.2{\tiny$\pm$11.4} & 36.0{\tiny$\pm$7.7} & 7.2{\tiny$\pm$2.9} & 40.8{\tiny$\pm$10.1} \\
        \midrule
        DrQ-v2 & Full & 27.2{\tiny$\pm$16.3} & 72.8{\tiny$\pm$7.4} & 21.6{\tiny$\pm$10.9} & 35.6{\tiny$\pm$13.1} \\
        \cite{yarats2022drqv2} & Denied & 2.8{\tiny$\pm$1.5} & 5.2{\tiny$\pm$1.9} & 0.8{\tiny$\pm$0.5} & 1.2{\tiny$\pm$0.8} \\
         & +\,\methodAbbr{} & 11.6{\tiny$\pm$6.0} & 40.4{\tiny$\pm$9.3} & 13.6{\tiny$\pm$5.4} & 20.4{\tiny$\pm$12.6} \\
        \midrule
        DreamerV3 & Full & 63.6{\tiny$\pm$10.5} & 80.4{\tiny$\pm$5.2} & 32.4{\tiny$\pm$14.8} & 47.2{\tiny$\pm$9.7} \\
        \cite{hafner2025dreamerv3} & Denied & 2.4{\tiny$\pm$0.7} & 6.0{\tiny$\pm$1.4} & 0.8{\tiny$\pm$0.8} & 2.0{\tiny$\pm$1.1} \\
         & +\,\methodAbbr{} & 31.6{\tiny$\pm$13.8} & 49.2{\tiny$\pm$4.9} & 17.6{\tiny$\pm$8.7} & 31.2{\tiny$\pm$7.3} \\
        \bottomrule
    \end{tabular*}
\end{table}

%% file: tables/simulation_planner.tex
\begin{table}[t]
    \centering
    \footnotesize
    \setlength{\tabcolsep}{1.5pt}
    \caption{Success rate (\%) of latent world models with planners on the Meta-World tasks of Table~\ref{tab:rl}, with 3 seeds and 50 episodes per task and seed}
    \label{tab:planner}
    \begin{tabular*}{\linewidth}{@{\extracolsep{\fill}}ll*{4}{c}@{}}
        \toprule
        Policy & Vision & \shortstack{Pick-out-\\of-hole} & \shortstack{Bin-\\picking} & \shortstack{Shelf-\\place} & \shortstack{Pick-\\place} \\
        \midrule
        DINO-WM & Full & 34.7{\tiny$\pm$5.8} & 31.3{\tiny$\pm$3.3} & 11.3{\tiny$\pm$4.4} & 28.7{\tiny$\pm$7.3} \\
        \cite{zhou2025dinowm} & Denied & 1.3{\tiny$\pm$0.7} & 0.0{\tiny$\pm$0.0} & 0.0{\tiny$\pm$0.0} & 1.3{\tiny$\pm$0.7} \\
         & +\,\methodAbbr{} & 16.7{\tiny$\pm$6.6} & 19.3{\tiny$\pm$1.8} & 7.3{\tiny$\pm$4.7} & 17.3{\tiny$\pm$4.1} \\
        \midrule
        V-JEPA 2-AC & Full & 26.0{\tiny$\pm$8.3} & 56.7{\tiny$\pm$4.8} & 7.3{\tiny$\pm$2.9} & 37.3{\tiny$\pm$5.5} \\
        \cite{assran2025vjepa2} & Denied & 0.0{\tiny$\pm$0.0} & 2.0{\tiny$\pm$1.2} & 0.0{\tiny$\pm$0.0} & 2.7{\tiny$\pm$0.7} \\
         & +\,\methodAbbr{} & 11.3{\tiny$\pm$3.3} & 32.7{\tiny$\pm$6.4} & 4.0{\tiny$\pm$2.3} & 20.0{\tiny$\pm$5.0} \\
        \midrule
        TD-MPC2 & Full & 71.3{\tiny$\pm$6.4} & 84.7{\tiny$\pm$2.4} & 41.3{\tiny$\pm$9.6} & 66.0{\tiny$\pm$4.2} \\
        \cite{hansen2024tdmpc2} & Denied & 2.7{\tiny$\pm$1.3} & 4.0{\tiny$\pm$1.2} & 0.7{\tiny$\pm$0.7} & 1.3{\tiny$\pm$1.3} \\
         & +\,\methodAbbr{} & 36.7{\tiny$\pm$7.7} & 56.0{\tiny$\pm$3.5} & 24.0{\tiny$\pm$5.8} & 41.3{\tiny$\pm$4.4} \\
        \midrule
        PLDM & Full & 18.7{\tiny$\pm$3.5} & 30.0{\tiny$\pm$6.9} & 4.7{\tiny$\pm$1.8} & 20.7{\tiny$\pm$3.7} \\
        \cite{sobal2025pldm} & Denied & 0.7{\tiny$\pm$0.7} & 1.3{\tiny$\pm$0.7} & 0.0{\tiny$\pm$0.0} & 0.0{\tiny$\pm$0.0} \\
         & +\,\methodAbbr{} & 8.0{\tiny$\pm$1.2} & 15.3{\tiny$\pm$2.7} & 2.0{\tiny$\pm$2.0} & 9.3{\tiny$\pm$3.7} \\
        \bottomrule
    \end{tabular*}
\end{table}

%% file: figures/scenes.tex
\begin{figure*}[t]
    \centering
    \begin{tikzpicture}[
        img/.style={inner sep=0pt, outer sep=0pt},
        lbl/.style={font=\footnotesize, inner sep=1pt},
        link/.style={draw=teal!60!gray, line width=0.7pt},
        frame/.style={draw=teal!60!gray, line width=0.9pt, rounded corners=1pt}]
        \node[img, anchor=south west] at (0.000,0) {\includegraphics[width=4.2cm]{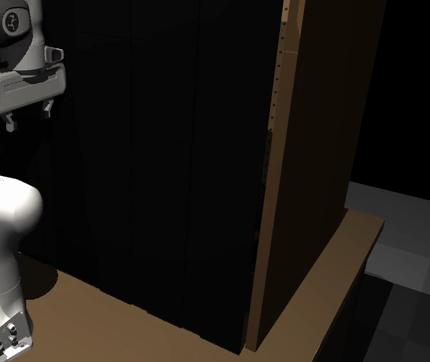}};
        \node[img, anchor=north west] (in0) at (0.000,-0.350) {\includegraphics[width=4.2cm,height=2.1cm]{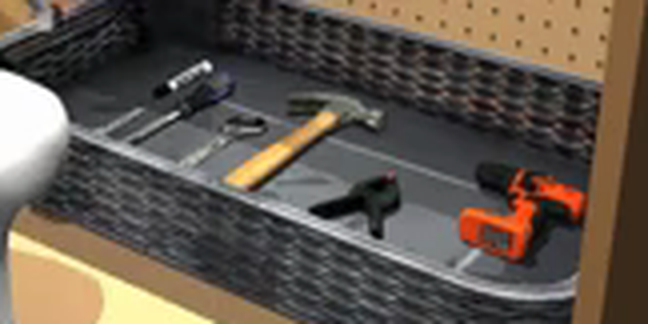}};
        \draw[frame] (0.147,2.071) rectangle (2.784,0.752);
        \draw[frame] (0.000,-0.350) rectangle (4.200,-2.450);
        \draw[link] (0.147,0.752) -- (0.000,-0.350);
        \draw[link] (2.784,0.752) -- (4.200,-0.350);
        \node[lbl] at (2.100,-2.700) {Toolbox};
        \node[img, anchor=south west] at (4.450,0) {\includegraphics[width=4.2cm]{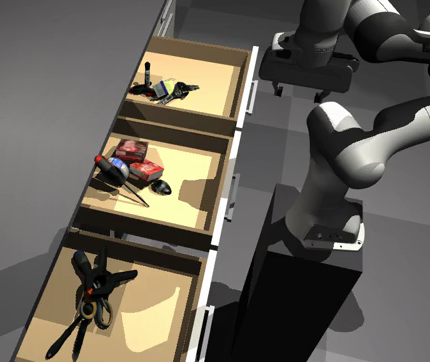}};
        \node[img, anchor=north west] (in1) at (4.450,-0.350) {\includegraphics[width=4.2cm,height=2.1cm]{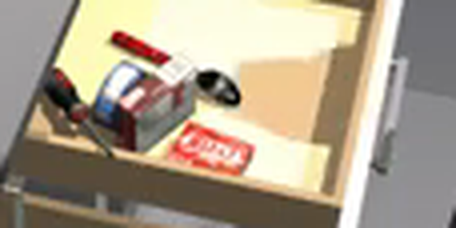}};
        \draw[frame] (5.134,2.071) rectangle (6.990,1.143);
        \draw[frame] (4.450,-0.350) rectangle (8.650,-2.450);
        \draw[link] (5.134,1.143) -- (4.450,-0.350);
        \draw[link] (6.990,1.143) -- (8.650,-0.350);
        \node[lbl] at (6.550,-2.700) {Drawer};
        \node[img, anchor=south west] at (8.900,0) {\includegraphics[width=4.2cm]{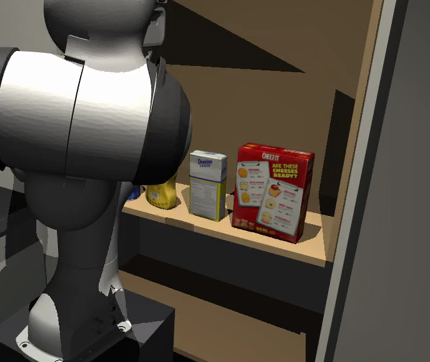}};
        \node[img, anchor=north west] (in2) at (8.900,-0.350) {\includegraphics[width=4.2cm,height=2.1cm]{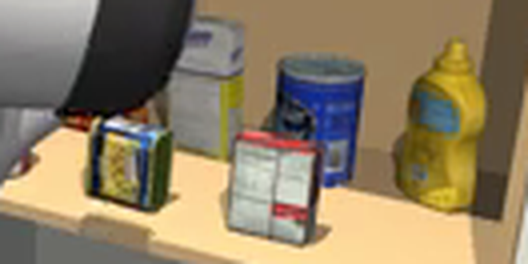}};
        \draw[frame] (10.121,2.315) rectangle (12.270,1.240);
        \draw[frame] (8.900,-0.350) rectangle (13.100,-2.450);
        \draw[link] (10.121,1.240) -- (8.900,-0.350);
        \draw[link] (12.270,1.240) -- (13.100,-0.350);
        \node[lbl] at (11.000,-2.700) {Pantry};
        \node[img, anchor=south west] at (13.350,0) {\includegraphics[width=4.2cm]{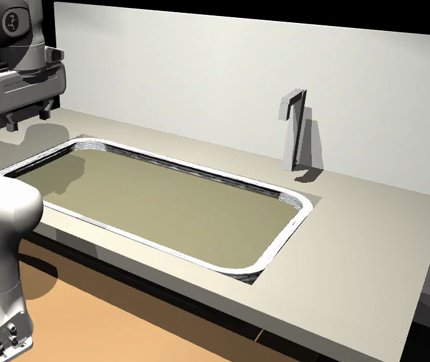}};
        \node[img, anchor=north west] (in3) at (13.350,-0.350) {\includegraphics[width=4.2cm,height=2.1cm]{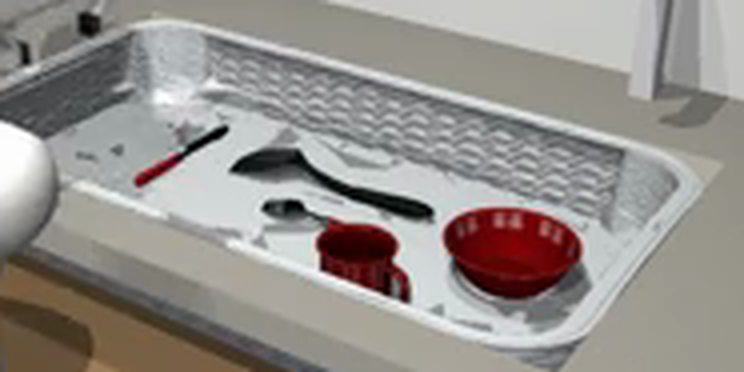}};
        \draw[frame] (13.545,2.266) rectangle (16.573,0.752);
        \draw[frame] (13.350,-0.350) rectangle (17.550,-2.450);
        \draw[link] (13.545,0.752) -- (13.350,-0.350);
        \draw[link] (16.573,0.752) -- (17.550,-0.350);
        \node[lbl] at (15.450,-2.700) {Sink};
        \node[lbl, rotate=90] at (-0.3,1.768) {Vision-denied};
        \node[lbl, rotate=90] at (-0.3,-1.400) {Occluder removed};
    \end{tikzpicture}
    \caption{The four retrieval scenes of Table~\ref{tab:results} at the start of an episode under vision denial. Each box marks the region that a physical occluder hides, and the inset below shows the same region from the same viewpoint with the occluder removed. The occluders are a curtain in front of the toolbox, a pile of objects in the drawer, the first row of the pantry shelf in front of the second, and opaque water in the sink. The occluder hides the objects that the instructions name from the camera, while they remain within reach of the robot. Each method retrieves a named object in 10 trials per scene on training objects and in 10 on held-out instances.}
    \label{fig:scenes}
\end{figure*}

%% file: tables/simulation_results.tex
\begin{table}[t]
    \centering
    \footnotesize
    \renewcommand{\arraystretch}{1.12}
    \caption{Retrievals of the named object on four vision-denied scenes, out of 40 trials per object set (10 trials per scene)}
    \label{tab:results}
    \begin{tabular*}{\linewidth}{@{\extracolsep{\fill}}clccc@{}}
        \toprule
         & & \multicolumn{2}{c}{Retrieved $\uparrow$} & Wrong \\
        \cmidrule{3-4}
        Input & Method & Training & Held-out & object $\downarrow$ \\
        \midrule
        \multirow{3}{*}{\rotatebox[origin=c]{90}{Vision}}
         & OpenVLA-OFT~\cite{kim2025oft} & 1/40 & 0/40 & 2/40 \\
         & FELT~\cite{li2026felt} & 8/40 & 1/40 & 4/40 \\
         & ViTacGen~\cite{wu2025vitacgen} & 5/40 & 0/40 & 3/40 \\
        \midrule
        \multirow{4}{*}{\rotatebox[origin=c]{90}{\shortstack{Vision\\and touch}}}
         & VT-WM~\cite{higuera2026vtwm} & 3/40 & 0/40 & 3/40 \\
         & VTLA~\cite{zhang2025vtla} & 8/40 & 2/40 & 4/40 \\
         & Tactile-VLA~\cite{huang2025tactilevla} & 12/40 & 2/40 & 7/40 \\
         & $\mathcal{N}_0$-VTLA~\cite{neote2026n0vtla} & 14/40 & 2/40 & 10/40 \\
        \midrule
        \multirow{7}{*}{\rotatebox[origin=c]{90}{Touch}}
         & UniTouch~\cite{yang2024unitouch} & 1/40 & 0/40 & 1/40 \\
         & Tactile MNIST~\cite{schneider2025tactilemnist} & 0/40 & 0/40 & 0/40 \\
         & MCTS touch~\cite{zhang2017mcts} & 8/40 & -- & 2/40 \\
         & AcTExplore~\cite{shahidzadeh2024actexplore} & 13/40 & 6/40 & 3/40 \\
         & MidasTouch~\cite{suresh2022midastouch} & 16/40 & -- & 12/40 \\
         & FingerSLAM~\cite{zhao2023fingerslam} & 21/40 & 8/40 & 4/40 \\
        \cmidrule{2-5}
         & \textbf{\methodAbbr{}}, locations & \textbf{35}/40 & 25/40 & 3/40 \\
         & \textbf{\methodAbbr{}}, tap lattice & 34/40 & \textbf{27}/40 & 6/40 \\
        \bottomrule
    \end{tabular*}

    \vspace{2pt}
    \parbox{\linewidth}{Training and Held-out count retrievals on training objects and on held-out instances. Wrong object counts the training-object trials that retrieved another object. A dash marks a method that requires the object mesh. The Vision group receives the camera image, alone or with touch synthesized from it. OpenVLA-OFT is the frozen policy with its vision-denied camera images and no touch, and \methodAbbr{} supplies rendered tokens to the same frozen policy. Every method receives the object locations, except \methodAbbr{} in the tap-lattice row.}
\end{table}

%% file: figures/exploration.tex
\begin{figure*}[t]
    \centering
    \setlength{\tabcolsep}{0.5pt}
    \renewcommand{\arraystretch}{0.5}
    \begin{tabular}{@{}c@{\hspace{2pt}}cccc@{\hspace{6pt}}c@{}cccc@{}}
        \rotatebox{90}{\parbox{0.075\textwidth}{\centering\scriptsize Contacts}} & \includegraphics[width=0.116\textwidth]{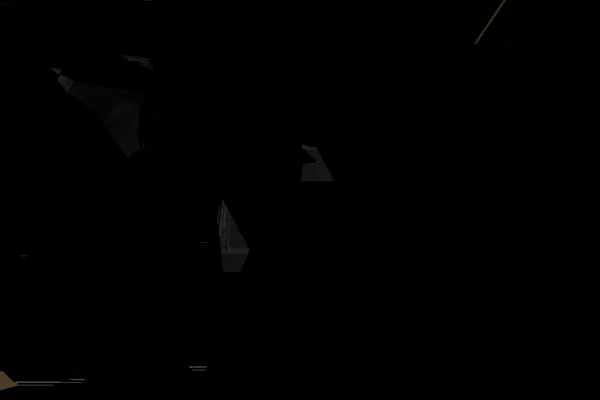} & \includegraphics[width=0.116\textwidth]{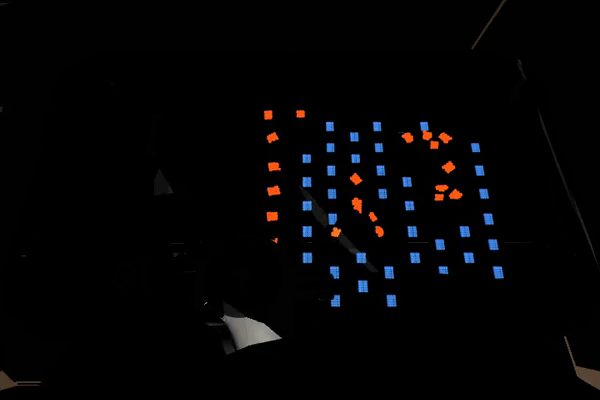} & \includegraphics[width=0.116\textwidth]{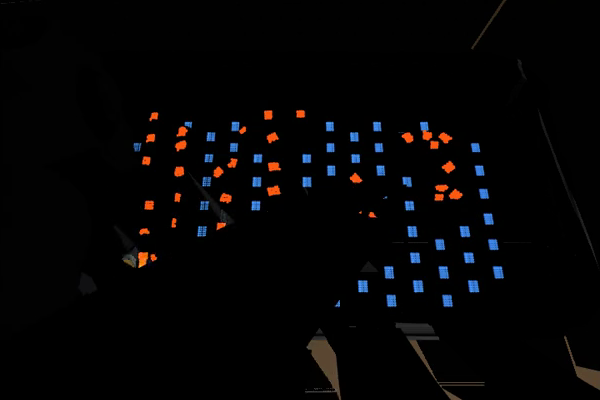} & \includegraphics[width=0.116\textwidth]{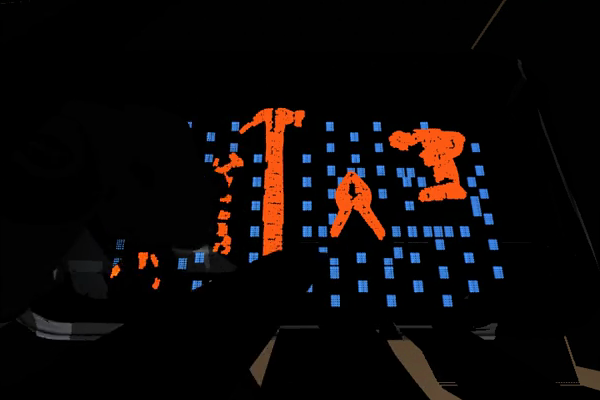} & & \includegraphics[width=0.116\textwidth]{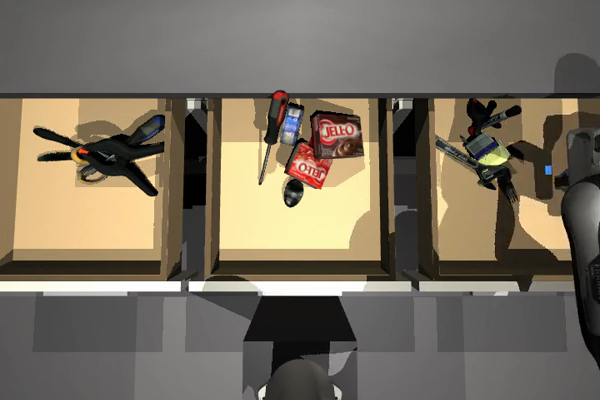} & \includegraphics[width=0.116\textwidth]{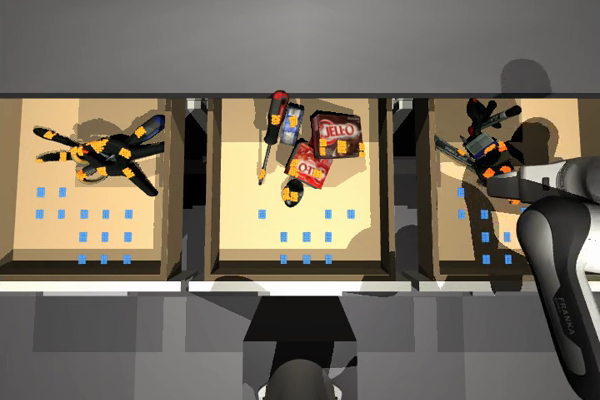} & \includegraphics[width=0.116\textwidth]{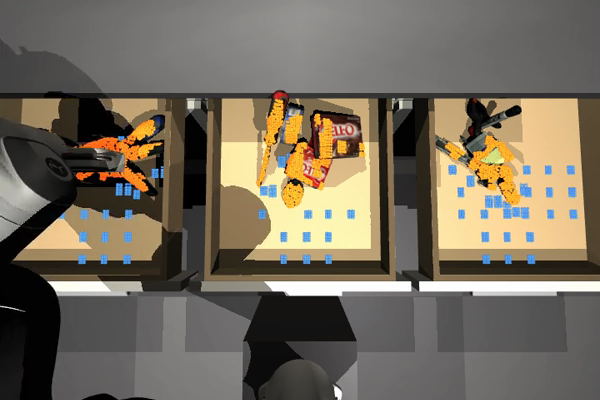} & \includegraphics[width=0.116\textwidth]{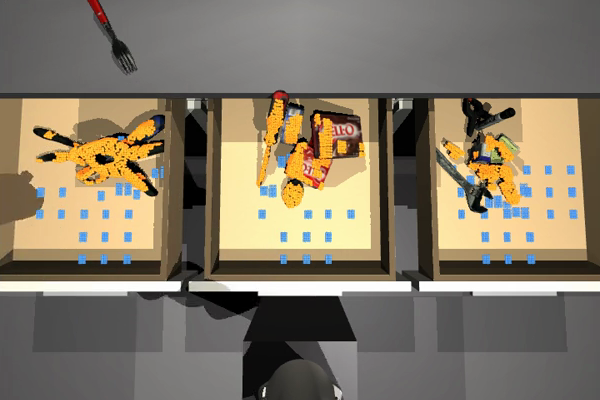} \\
        \rotatebox{90}{\parbox{0.075\textwidth}{\centering\scriptsize Tokens $\hat{Z}$}} & \includegraphics[width=0.116\textwidth]{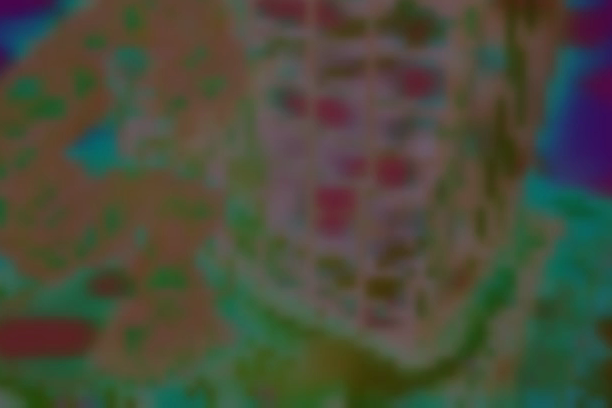} & \includegraphics[width=0.116\textwidth]{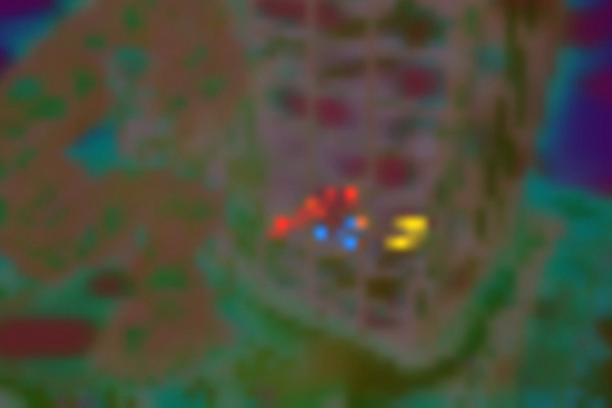} & \includegraphics[width=0.116\textwidth]{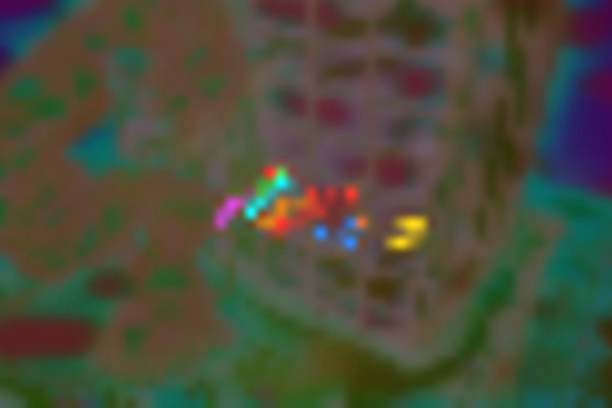} & \includegraphics[width=0.116\textwidth]{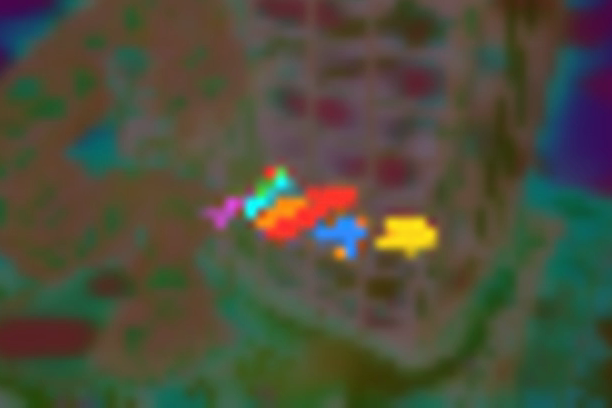} & & \includegraphics[width=0.116\textwidth]{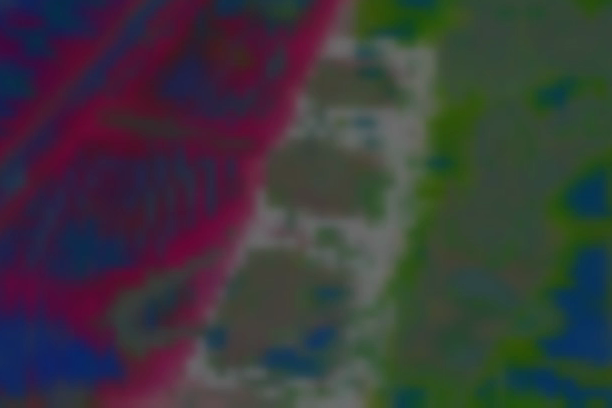} & \includegraphics[width=0.116\textwidth]{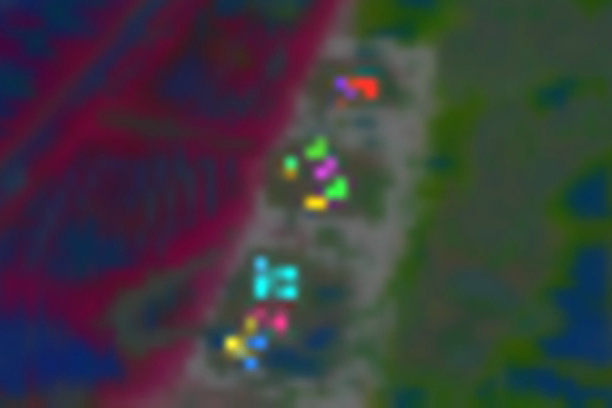} & \includegraphics[width=0.116\textwidth]{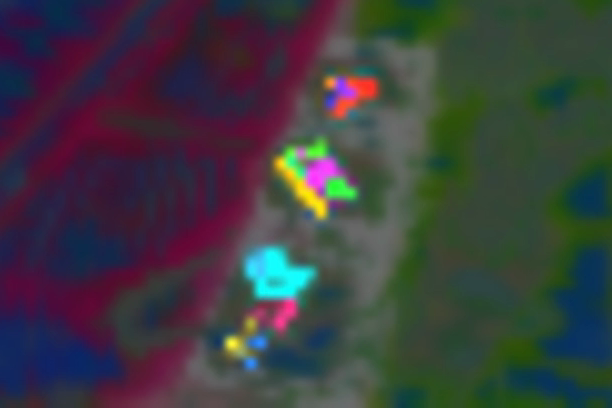} & \includegraphics[width=0.116\textwidth]{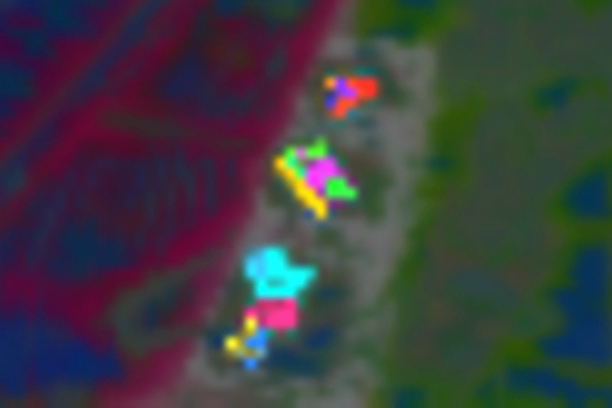} \\[1pt]
        & \multicolumn{4}{c}{\footnotesize Toolbox} & & \multicolumn{4}{c}{\footnotesize Drawer} \\[4pt]
        \rotatebox{90}{\parbox{0.075\textwidth}{\centering\scriptsize Contacts}} & \includegraphics[width=0.116\textwidth]{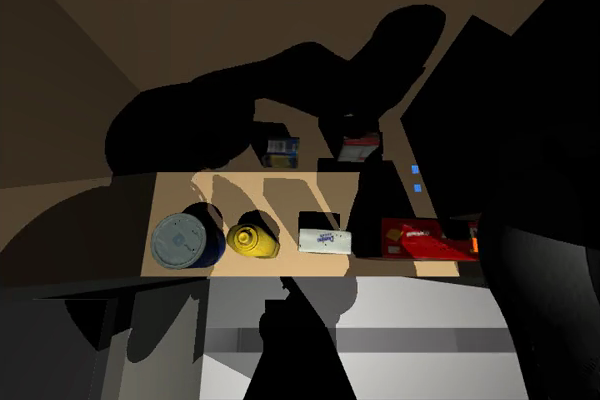} & \includegraphics[width=0.116\textwidth]{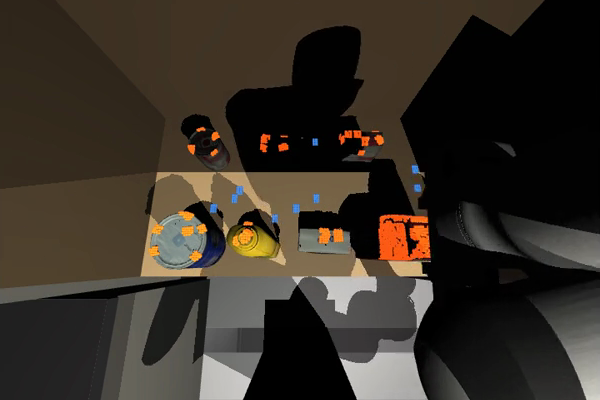} & \includegraphics[width=0.116\textwidth]{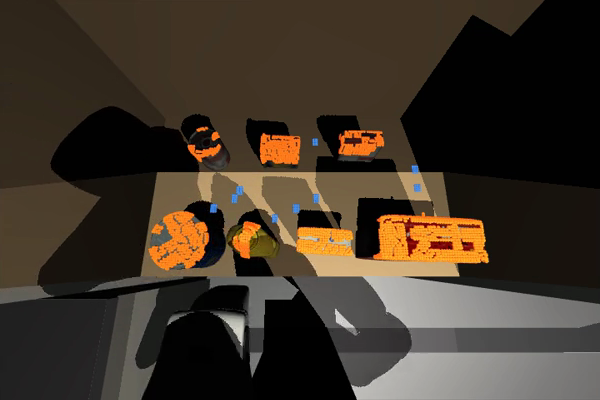} & \includegraphics[width=0.116\textwidth]{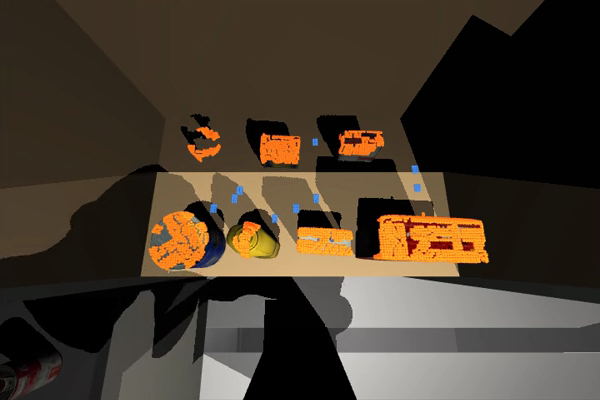} & & \includegraphics[width=0.116\textwidth]{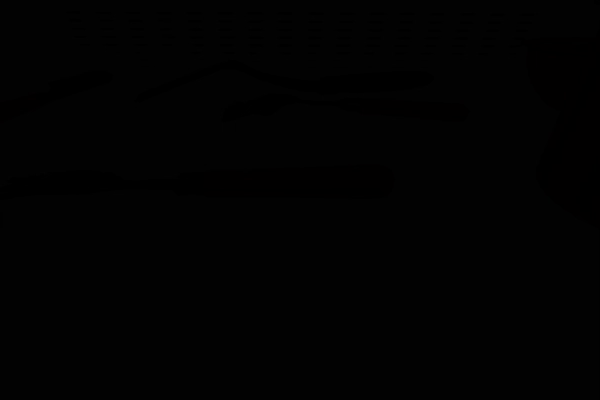} & \includegraphics[width=0.116\textwidth]{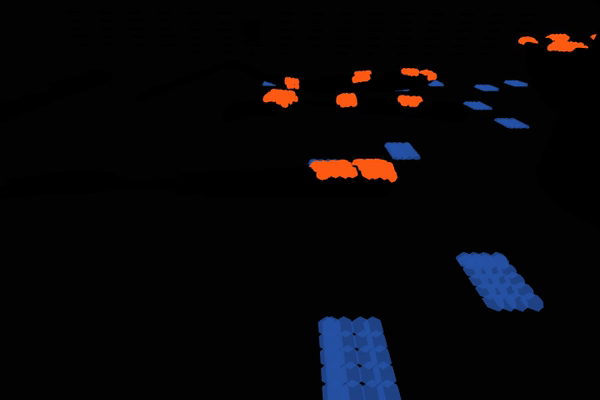} & \includegraphics[width=0.116\textwidth]{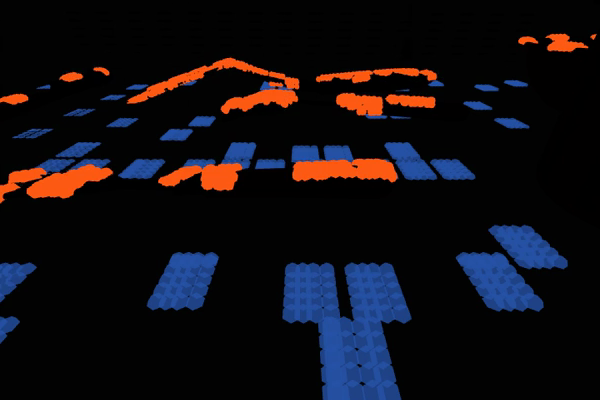} & \includegraphics[width=0.116\textwidth]{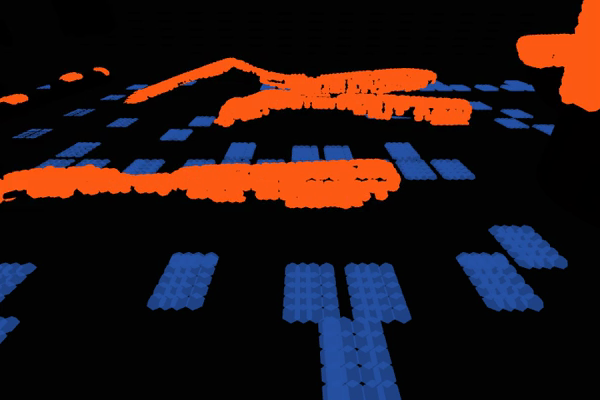} \\
        \rotatebox{90}{\parbox{0.075\textwidth}{\centering\scriptsize Tokens $\hat{Z}$}} & \includegraphics[width=0.116\textwidth]{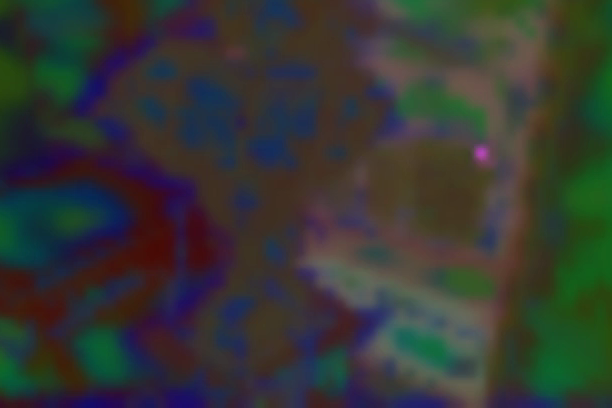} & \includegraphics[width=0.116\textwidth]{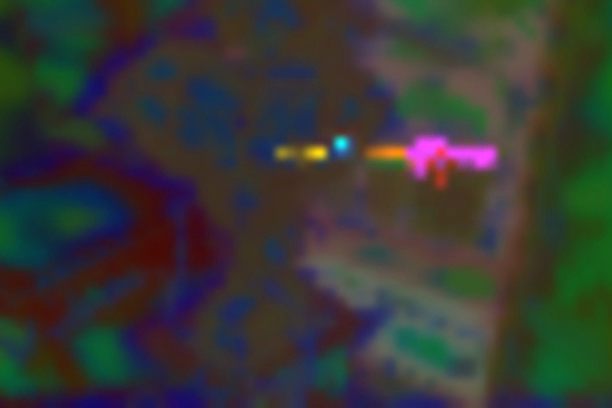} & \includegraphics[width=0.116\textwidth]{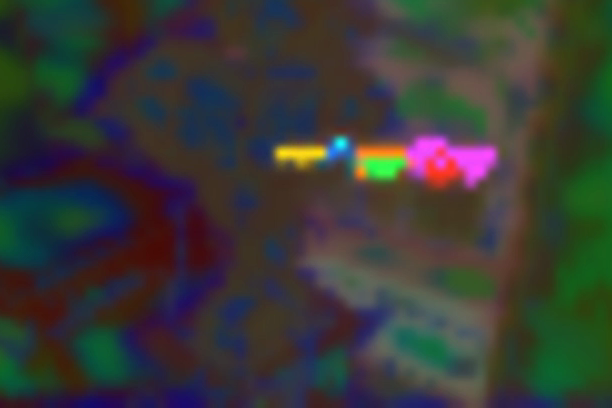} & \includegraphics[width=0.116\textwidth]{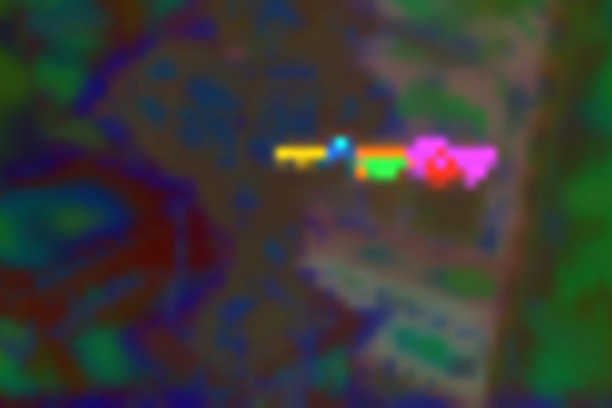} & & \includegraphics[width=0.116\textwidth]{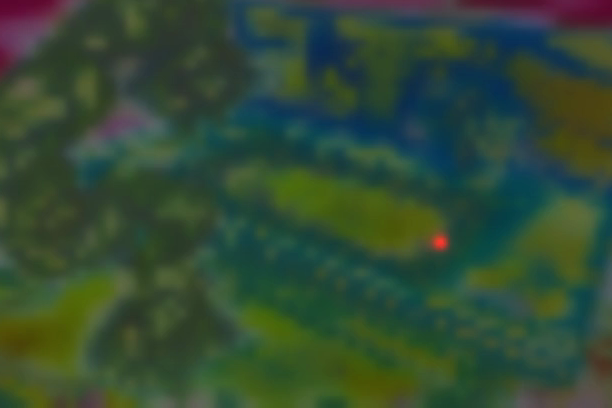} & \includegraphics[width=0.116\textwidth]{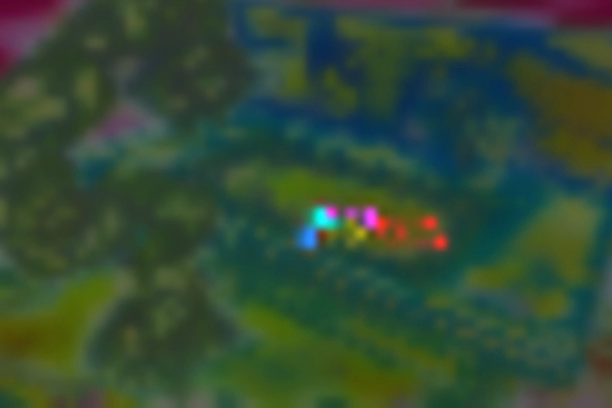} & \includegraphics[width=0.116\textwidth]{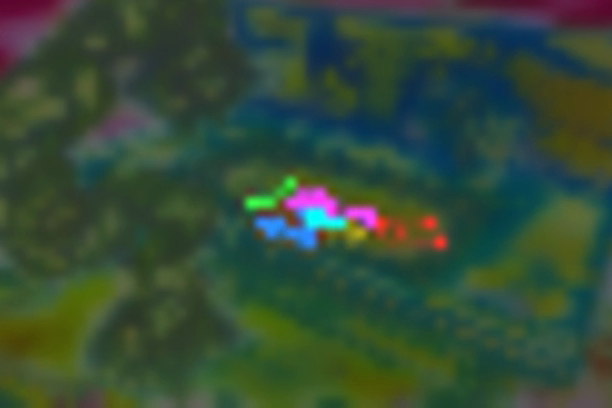} & \includegraphics[width=0.116\textwidth]{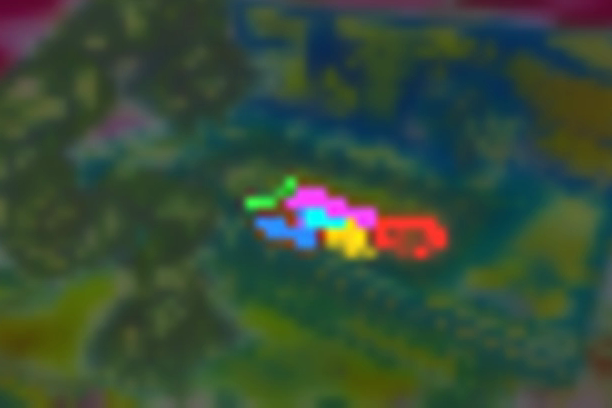} \\[1pt]
        & \multicolumn{4}{c}{\footnotesize Pantry} & & \multicolumn{4}{c}{\footnotesize Sink} \\
    \end{tabular}
    \caption{Exploration in the four retrieval scenes without the locations $\mu_i$, from left to right as contacts accumulate. For each scene, the top row shows a view of the hidden region, which the policy does not receive, with the lattice taps (blue) and the contact points on objects (orange), and the bottom row shows the first three principal components of the rendered tokens $\hat{Z}$, in which object tokens appear as the belief resolves each cluster.}
    \label{fig:exploration}
\end{figure*}

%% file: sections/section-6-conclusion.tex
\section{Conclusion}
\label{sec:conclusion}

This paper asked whether a frozen, camera-conditioned policy needs to observe the objects it manipulates, or only needs tokens that match the output of its vision encoder. \methodAbbr{} tests this question by translating active touch into the visual-token space of the policy. A tactile world model infers the shape and pose of hidden objects from contacts that it selects by expected information gain, and a touch-to-token renderer composites retrieved encoder tokens onto the tokens of the vision-denied scene and refines them. In our simulation experiments, 21 frozen policies from five classes fall below 3\% task-averaged success under vision denial and recover between 47\% and 70\% of their full-vision success rate with \methodAbbr{}, and on four retrieval scenes \methodAbbr{} retrieves the named object in 25 of 40 trials on held-out instances, where the strongest of 13 baselines reaches 8. These preliminary results suggest that the visual-token space of a frozen policy can serve as an interface for a sense absent from its training, without demonstrations in that sense and without any change to the policy. For the policies in our experiments, they are consistent with a positive answer to the reverse of Molyneux's problem, namely that a policy that learned its object representations from camera images can be conditioned on tactile input through a learned mapping. Future work will test this interface on a physical robot, together with the other experiments that Sec.~\ref{sec:limitations} outlines.

%% file: sections/section-7-limitations.tex
\section{Limitations and Future Work}
\label{sec:limitations}

\paragraph{Scope of the evidence}
The evidence in this paper is preliminary in five respects. First, all experiments run in simulation, including the tactile sensors, so the results do not yet show that \methodAbbr{} transfers to physical contact. Second, we report no ablations, so we cannot separate the contributions of contact selection, the belief, the composite, and the refiner. Third, the retrieval scenes use 10 trials per scene, and we test exploration without the $\mu_i$ only on these scenes and only for \methodAbbr{}. Fourth, the benchmarks implement vision denial by excluding the objects from the rendered images, whereas a physical occluder also changes the image around the objects. Fifth, each policy class runs on its own benchmark, so the comparison across classes does not separate the policy class from the benchmark.

\paragraph{Limitations of the method}
The method has four limitations of its own. First, the rendered object tokens remain at their estimated poses during execution, so $\hat{Z}_k$ does not show an object after the policy has moved it, which is a candidate explanation for the lower recovered fraction on long-horizon tasks. The wrist-camera tokens also remain vision-denied, so a policy receives no object information from that view. Second, \methodAbbr{} restricts the pose to position and yaw on a support surface and treats each cluster as one object, so it renders a tilted or stacked object upright and merges objects that are in contact. Third, touch determines shape but not appearance. \methodAbbr{} therefore narrows the candidates to a shape class, and without a second cue it cannot separate objects that share a shape and differ only in appearance, such as the grocery items of LIBERO-Object. For the same reason, a held-out instance appears as its nearest training shape with the appearance of that training object, which presumes a training object of the same category, and object categories absent from training remain untested. Fourth, \methodAbbr{} requires calibrated cameras, rigid objects, and one token bank and one refiner per policy.

\paragraph{Future work}
Five experiments follow from these limitations. To test whether fixed object tokens explain the long-horizon gap, we will update the object tokens during execution and measure the recovered fraction as a function of the task horizon. To separate the contributions of the components, we will ablate contact selection, the belief, and the refiner with each term of its loss, and render ground-truth shapes and poses to separate estimation error from rendering error. To test physical transfer, we will repeat the retrieval scenes on a physical robot. To test exploration further, we will evaluate the benchmarks without the $\mu_i$ and with three-dimensional poses, and compare the tap lattice with alternative exploration strategies. To test generalization beyond the training categories, we will evaluate on object categories absent from training.